\documentclass[10pt,twocolumn]{article}
\usepackage[margin=0.75in]{geometry}
\usepackage{amsmath,amssymb,amsthm}
\usepackage{booktabs}
\usepackage{graphicx}
\usepackage{xcolor}
\usepackage{hyperref}
\usepackage{microtype}
\usepackage{caption}
\usepackage{subcaption}
\usepackage{algorithm}
\usepackage[noend]{algpseudocode}
\usepackage[numbers,sort&compress]{natbib}

\newcommand{\reg}{REG}
\newcommand{\cfg}{CFG}
\newcommand{\hps}{HPSv2}
\newcommand{\ir}{ImageReward}
\newcommand{\kid}{patch-KID}
\newcommand{\vcond}{v_{\mathrm{c}}}
\newcommand{\vunc}{v_{\mathrm{u}}}

\title{Guidance Does Not Extrapolate:\\Resolution-Equivariant Guidance for Diffusion Transformers}
\author{Pourya Moghadam\\
University of Toronto, Toronto, Canada\\
\texttt{pourya.moghadam@utoronto.ca}}
\date{}

\begin{document}
\maketitle

\begin{abstract}
Diffusion transformers can be pushed well beyond their training resolution by adjusting their positional encoding, but classifier-free guidance is left at its training-resolution setting. We show that this setting does not extrapolate: on Lumina-Image~2.0, an 11{,}800-image sweep from 1K to 4K finds that the guidance weight that is optimal and flat at the native resolution collapses at 3K and 4K, where the best weight is four times larger and quality is still far below native. A band dissection of the guidance signal locates the cause in the coarse band of the model's base prediction, which is wrong in the same way in the conditional and unconditional branches, so that no guidance weight can repair it. We propose Resolution-Equivariant Guidance (\reg{}), a training-free sampling rule with no per-resolution hyperparameters: the sub-native band of the prediction is taken from an extra pass at the native resolution on the average-pooled latent, whose noise level follows in closed form; further passes are added at every octave above native; and the band above the native Nyquist frequency, which the model has never seen, receives three times the native weight. With the native weight unchanged, \reg{} holds 29--31 \hps{} from 3K to 6K on Lumina-Image~2.0 where plain guidance at the same weight falls to 22, 14 and 8 at 3K to 5K, and it is above the best re-tuned plain weight at every size (paired differences $+1.4$, $+3.4$, $+7.9$ and $+15.2$ \hps{} at 3K, 4K, 5K and 6K), with equal or better text alignment, texture statistics and subject counts, at 4--14\,\% extra compute and no extra memory. The gains transfer to Qwen-Image at 3K and, under its stock timestep schedule, at 5K ($+4.4$ \hps{} over the strong plain weight); at 4K with a capped schedule Qwen-Image ties. On DrawBench prompts \reg{} leads the re-tuned weight by $+6.6$ \hps{} on Lumina-Image~2.0 at 4K and $+5.4$ on Qwen-Image at 3K, in every category. On GenEval at 4K, where a detector checks objects, counts, colours and positions, \reg{} scores 0.68 against 0.24 for the re-tuned weight (0.72 at native resolution, same prompts and seeds). The single-anchor case of \reg{} recovers Upsample Guidance in flow-matching form; the diagnosis, the octave rule and the super-native term are new.

\end{abstract}
\footnotetext{Code, job files and scored results: \url{https://github.com/Pourya-Moghadam/resolution-equivariant-guidance}.}

\section{Introduction}
\label{sec:intro}

Text-to-image diffusion transformers are trained at a fixed resolution, about one megapixel, and asked for more. A line of recent work makes the model itself extrapolate: by rescaling or re-weighting the rotary position encoding (dynamic NTK, YaRN, DyPE~\citep{dype2025}, SEGA~\citep{sega2026}, UltraImage~\citep{ultraimage2025}), a model trained at 1K produces coherent 2K and 4K images with no training. Every one of these methods samples with classifier-free guidance~\citep{ho2022cfg} at the weight and schedule the model ships with, tuned at the training resolution; and every paper on guidance itself, from the original to the frequency-decoupled, interval and perturbation variants~\citep{fdg2025,interval2024,pag2024,seg2024,tpg2025}, evaluates at the training resolution. Whether guidance extrapolates has not been asked.

\begin{figure*}[t]
\centering
\includegraphics[width=\textwidth]{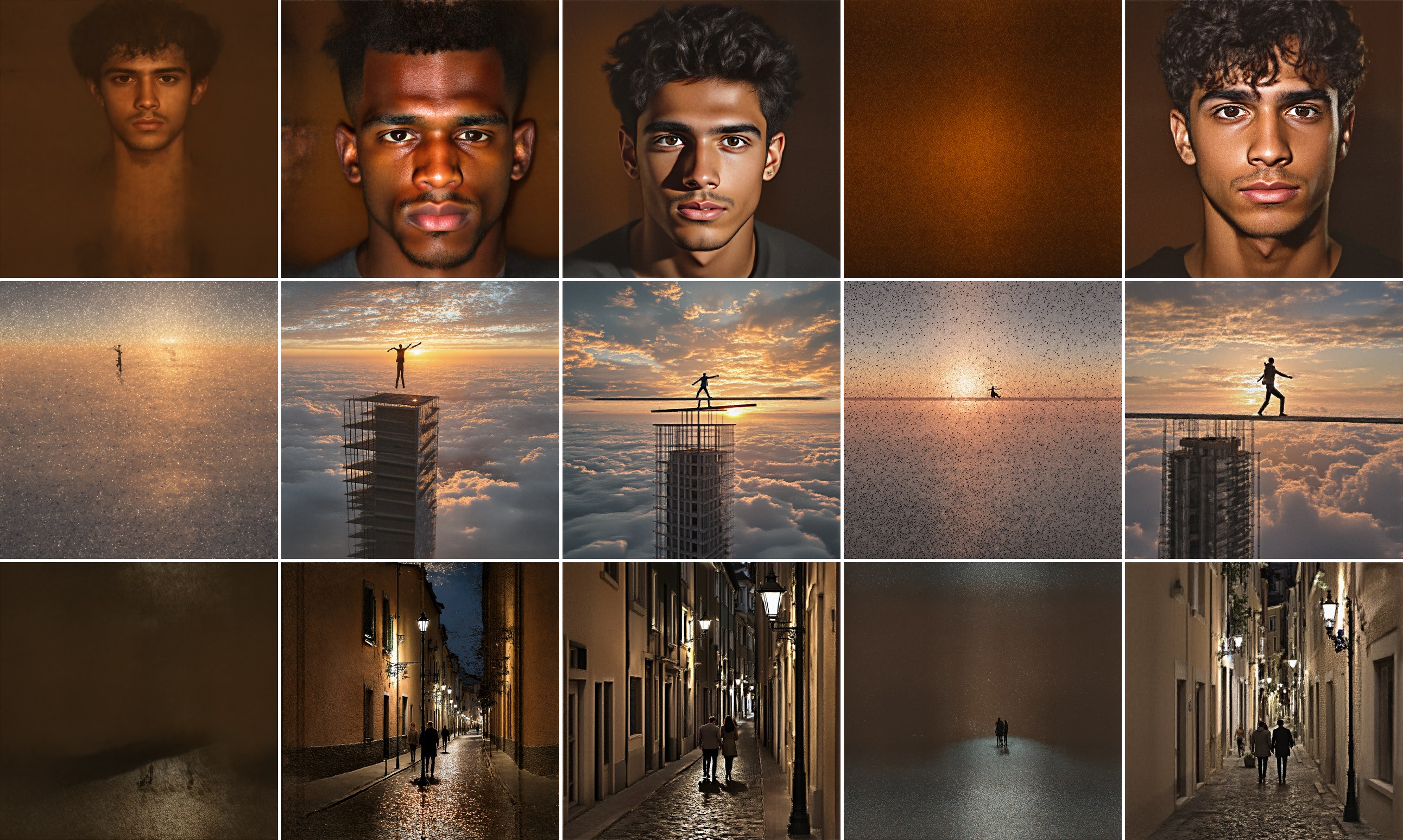}
\caption{Lumina-Image~2.0 (trained at 1K) sampled at 4K and 6K on three of the evaluation prompts, same seed in every row. Columns: 4K plain \cfg{} at the native weight $w = 4$; 4K plain \cfg{} at the best re-tuned weight $w = 16$; 4K \reg{} at $w = 4$; 6K plain \cfg{} at $w = 16$; 6K \reg{} at $w = 4$. At the native weight plain guidance washes the image out; the re-tuned weight recovers the subject at 4K with over-guided contrast, and no longer works at 6K. \reg{} keeps the native weight and the native look at both sizes.}
\label{fig:teaser}
\end{figure*}

It does not. On Lumina-Image~2.0~\citep{lumina2}, an 11{,}800-image sweep over guidance weights and intervals at 1K to 4K shows that the weight is nearly irrelevant at the native resolution (every weight from 5 to 12 within 0.2 \hps{}) and decisive above it: at 4K the native weight scores 14.3 \hps{} against 31.8 at 1K, the best weight is four times larger and still 4.6 points short, and the images it buys have duplicated subjects and pixel-scale speckle. Practitioners know a version of this as folklore (``high resolution wants more CFG''), and some extrapolation papers hand-tune the weight per size; we measure it, and then ask why.

The why is not where one would look first. The guidance difference, the quantity that \cfg{} scales, keeps its relative size under extrapolation; the hypothesis that it shrinks, and the rule that would follow from it, are refuted by direct measurement. A band dissection of the optimum shows that only the coarsest band, the one spanning the native image, responds to resolution. And a pair of replacement experiments shows that the error in that band sits in the \emph{base prediction}, identically in the conditional and unconditional branches: replacing the coarse band of the guidance difference from a native-resolution pass does nothing, replacing the coarse band of the base prediction restores the native weight curve. Guidance amplifies the difference between two branches, so no weight can remove an error they share; a larger weight only scales the still-informative difference up against it.

From that diagnosis follows a method with no per-resolution parameters. Resolution-Equivariant Guidance (\reg{}) evaluates the model once more per step at the training resolution, on the average-pooled latent, whose noise level after pooling is known in closed form, and takes the native band of the prediction from that pass; it repeats this at every octave above native; and it gives the band above the native Nyquist frequency, which the model never saw in training, three times the native weight, with the opposite sign to what we first expected. The single-anchor case is Upsample Guidance~\citep{ug2024} written for flow matching; the octave rule and the super-native term are what make it hold at $r \ge 4$, and the ablation separates their contributions. At $r = 1$ the rule is plain \cfg{}.

With the native weight unchanged, \reg{} holds 29--31 \hps{} from 3K to 6K on Lumina-Image~2.0, where plain guidance at the same weight falls to 22, 14 and 8 at 3K to 5K, and it is above the best re-tuned weight at every size by $+1.4$, $+3.4$, $+7.9$ and $+15.2$ \hps{} (paired over prompts, all intervals clear of zero), with equal or better text alignment, texture statistics and subject counts, the same preference scores under both extrapolation branches of DyPE, and $+4$ to $+14\,\%$ compute at the memory of the plain pass. On Qwen-Image~\citep{qwenimage} the gain is $+2.5$ \hps{} at 3K over the best weight; at 4K \reg{} ties it on preference and alignment and wins on \ir{} and duplicated subjects; at 5K, under the model's stock schedule, it is $+4.4$ above plain $w = 16$. We report the tie as a tie.

\paragraph{Contributions.}
(i)~The first systematic measurement of classifier-free guidance under resolution extrapolation, showing that the guidance optimum shifts fourfold from 1K to 4K and that re-tuning recovers only part of the loss. (ii)~A diagnosis by band dissection and replacement: the error is a shared coarse-band error of the base prediction, not a change in the guidance signal, with the magnitude-matching hypothesis refuted by measurement. (iii)~\reg{}, a training-free sampling rule with no per-resolution hyperparameters, derived from the diagnosis, which reduces to plain \cfg{} at the native resolution and to Upsample Guidance in its single-anchor case. (iv)~An evaluation on two diffusion transformers at 3K to 6K with paired statistics, ablations of every component, and negative results on perturbation guidance and on the alternatives we tried first.

\section{Related Work}
\label{sec:related}

\paragraph{Resolution extrapolation of diffusion transformers.}
Rotary position encoding lets a transformer be queried on a larger grid than it was trained on, and the extrapolation methods differ in how they keep attention well behaved there: frequency rescaling (dynamic NTK, YaRN~\citep{yarn2023}), per-step re-weighting of the RoPE frequency bands over the sampling trajectory (DyPE~\citep{dype2025}), spectral-energy re-weighting (SEGA~\citep{sega2026}), and UltraImage~\citep{ultraimage2025}. Earlier, for convolutional models, ScaleCrafter~\citep{scalecrafter2023} dilated convolution kernels, and a family of methods anchors the \emph{latent} at the native resolution and upsamples it, by progressive upscaling or by a guidance-like correction toward the low-resolution sample (HiFlow~\citep{hiflow2025}, ResMaster~\citep{resmaster2024}, FreCaS~\citep{frecas2024}). All of them sample with the model's native guidance settings; the hand-tuned exceptions (a larger weight at high resolution in RectifiedHR~\citep{rectifiedhr2025} and FreCaS, guidance switched off in URAE~\citep{urae2025} and Switti~\citep{switti2024}) report the symptom we measure without an explanation. \reg{} is orthogonal to the extrapolation method, which we vary in Section~\ref{sec:main}, and it anchors the \emph{prediction}, not the latent, at a derived noise level.

\paragraph{Guidance.}
Classifier-free guidance~\citep{ho2022cfg} and its variants are studied at the training resolution: limiting guidance to an interval~\citep{interval2024}, decoupling the weight by frequency band~\citep{fdg2025}, and perturbation guidance, which replaces the unconditional branch by a degraded one (PAG~\citep{pag2024}, SEG~\citep{seg2024}, TPG~\citep{tpg2025}). The frequency-decoupled form is the tool of our band dissection, with its cutoff placed in cycles per image so that a band means the same level of detail at every size. The closest method to ours is Upsample Guidance~\citep{ug2024}, which adds to the score at the target resolution a correction computed on the downsampled sample at a matched time; the single-anchor case of \reg{} is that rule written for flow matching. Upsample Guidance was proposed for latent-diffusion U-Nets at $2\times$ as a heuristic; we arrive at it from the band dissection, show that it is the base prediction and not the guidance difference that must be anchored, and add the octave pyramid and the super-native term that carry it to $r = 4$ to $6$ on transformers.

\paragraph{Timestep schedules at high resolution.}
Flow-matching models shift their timestep schedule with the token count~\citep{sd3} because low frequencies average over more tokens and their signal-to-noise ratio rises; this is the same observation that gives Eq.~\eqref{eq:sigma-prime}, applied per band rather than to the whole sample. Qwen-Image's uncapped shift at 4K is a case in point (Section~\ref{sec:qwen}): it hurts every method, and we cap it for every method in the 4K comparison; the 5K comparison uses the stock shift.

\section{Guidance Does Not Extrapolate}
\label{sec:finding}

\begin{figure*}[t]
\centering
\includegraphics[width=\textwidth]{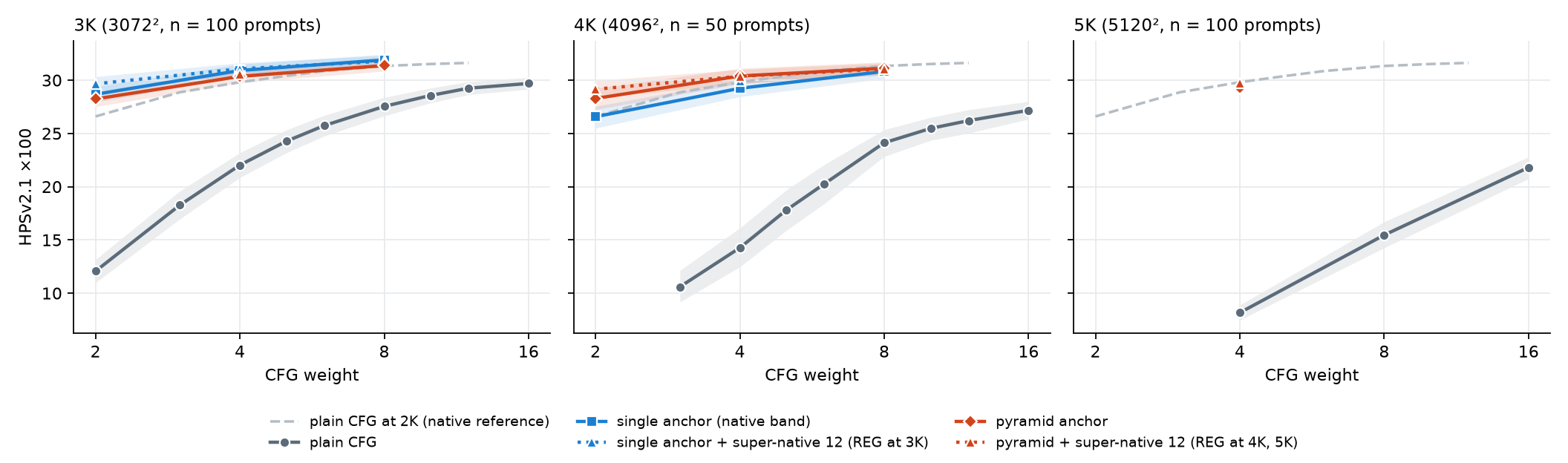}
\caption{\hps{} against the guidance weight on Lumina-Image~2.0 at 3K, 4K and 5K (bands: 95\,\% CI over prompts). Plain \cfg{} (grey) needs a four times larger weight at 4K than at 1K and still falls short of the native curve (dashed: plain \cfg{} at 2K, where the model is near native); with the native-band anchors (blue: single, red: pyramid; dotted: with the super-native term, i.e.\ the full \reg{} rule) every weight behaves as at native resolution.}
\label{fig:sweep}
\end{figure*}

\paragraph{The sweep.}
We sample Lumina-Image~2.0 with dynamic NTK extrapolation at 1K, 2K, 3K and 4K ($r = 1, 2, 3, 4$) for every guidance weight $w \in \{2, 3, 4, 5, 6, 8, 10, 12, 16\}$ and four guidance intervals, on 200 prompts at 1K and 2K, 100 at 3K and 50 at 4K: 11{,}800 images, scored with \hps{}, \ir{}, CLIP, \kid{} and the subject counter. Figure~\ref{fig:sweep} shows \hps{} against $w$ at each size.

At the native resolution the weight hardly matters: \hps{} is within 0.2 of its maximum for every $w$ from 5 to 12, and $w = 4$, the model's default, is 0.4 below it. At 2K the curve still rises slowly to $w = 12$. At 3K and 4K it is a different object: $w = 2$ and $3$ collapse (12.1 and 10.6 \hps{}), the native $w = 4$ gives 22.0 and 14.3, and the score keeps rising through $w = 16$, the largest weight we ran, to 29.7 and 27.2 (26.6 on the 100 prompts of Section~\ref{sec:main}), still below the native 31.8. At 5K the native weight gives 8.2, the subject is absent from 60\,\% of single-subject images, and $w = 16$ reaches 21.8. The guidance interval moves the level by at most 1.5 \hps{} and never the shape. CLIP score and \ir{} tell the same story; \kid{} keeps improving to $w = 16$ while the images are visibly over-guided, so it detects the floor rather than the optimum.

So the usable range of the guidance weight moves up with the resolution, by about a factor of four from 1K to 4K, and re-tuning recovers only part of the loss: the best 4K weight is 4.6 \hps{} below native, and it buys its contrast with duplicated subjects (8\,\% of single-subject images at $w = 16$ against 3\,\% at 1K) and a white speckle at the pixel scale.

\paragraph{What does not explain it.}
The natural hypothesis is that the guidance signal shrinks: that under extrapolation the difference $\Delta = \vcond - \vunc$ in the coarse band becomes small relative to the base prediction, so that the native weight under-guides the layout. We measured it. The per-step ratio $\|B_{\mathrm{low}}\Delta\| / \|B_{\mathrm{low}}\vcond\|$, with the band cutoff fixed in cycles per image, has median 0.040, 0.035, 0.034 and 0.045 at 1K to 4K: the relative size of the coarse-band guidance is preserved, and even grows a little at 4K. The weight the magnitude-matching rule predicts, 4 to 5, is where the band dissection below shows the coarse band needs about 8. Guidance is not too small at high resolution; it is applied to something else.

Two spectral facts point at where. First, the share of $\Delta$'s power above the native Nyquist frequency is below 1\,\% at 1K and 17\,\% at 4K: a sixth of the guidance signal at 4K lives at frequencies the model never guided during training, the band where the speckle appears. Second, a band dissection of the optimum with frequency-decoupled guidance (one weight per band, cutoffs in cycles per image) shows that only the band spanning the native image responds to resolution: its optimal weight goes from about 4 at 1K to about 8 at 4K (window 6--10), while every finer band is indifferent between 2 and 8. The whole resolution dependence of the \cfg{} optimum is the coarse band's.

\begin{figure*}[t]
\centering
\includegraphics[width=\textwidth]{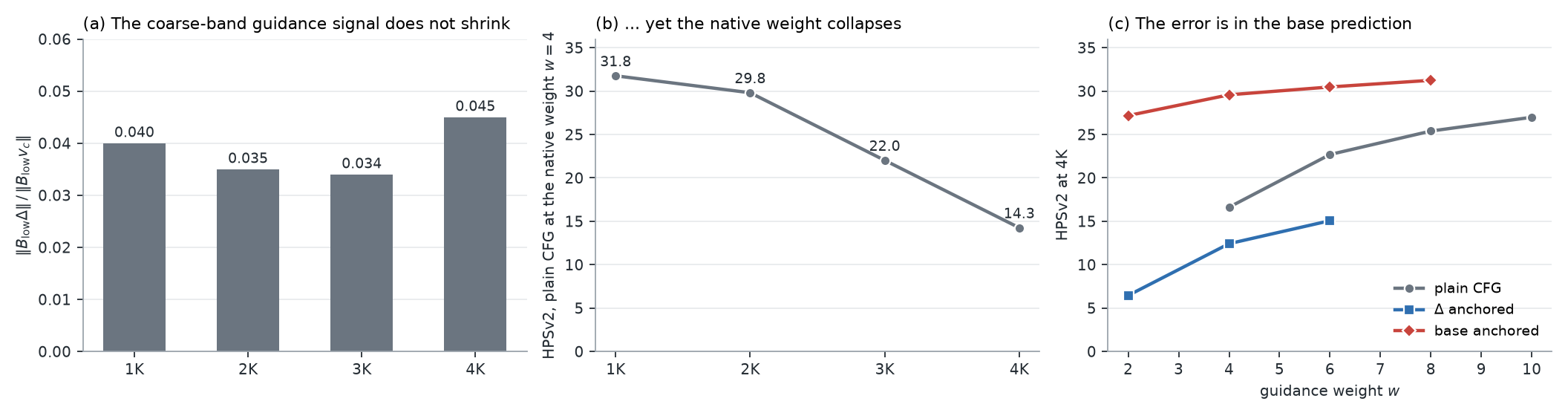}
\caption{The diagnosis on Lumina-Image~2.0. (a)~The relative size of the guidance difference in the band spanning the native image (median over sampling steps, 6 prompts) is the same at every output size, so the native weight does not under-guide. (b)~Plain \cfg{} at that weight nevertheless collapses. (c)~Replacement experiment at 4K (6 pilot prompts): taking the coarse band of the guidance difference $\Delta$ from a native-resolution pass is worse than plain \cfg{}; taking the coarse band of the base prediction from the same pass restores a flat weight curve near the native score.}
\label{fig:diagnosis}
\end{figure*}

\paragraph{Where the error is.}
Figure~\ref{fig:diagnosis} summarises the argument. The coarse band of the prediction at $r > 1$ can be wrong in two ways: in the guidance difference, or in the base prediction that both branches share. The two are separable by experiment, because the band can be replaced from a pass at the native resolution (Section~\ref{sec:anchor}) for either one. Replacing the coarse band of $\Delta$ alone leaves 4K images below plain \cfg{} at every weight. Replacing the coarse band of the base prediction, at the unchanged native weight, gives coherent 4K images where $w = 4$ collapses, and the 3K weight curve of the anchored sampler coincides with the 2K plain curve within 0.3 \hps{} at $w = 2$, 4 and 8, with the sensitivity to doubling the weight back at the native 1 point (plain: 3.5 at 3K, 8.8 at 4K). The error is in the base prediction's coarse band, it is the same in the conditional and unconditional branches, and raising $w$ helps only because the guidance difference, which is still informative, is scaled up against it. That is the diagnosis the method is built on: once the base is native in the band where the model is unreliable, the guidance weight stays native. The remaining gap at 4K (1.5--2 \hps{} below the 2K curve) is what the pyramid and the super-native term close.

\section{Resolution-Equivariant Guidance}
\label{sec:method}

\paragraph{Setting.}
We consider flow-matching diffusion transformers that predict a velocity $v_\theta(x_\sigma, \sigma, c)$ for the noisy latent $x_\sigma = (1-\sigma)\,x_0 + \sigma\,\epsilon$, $\epsilon \sim \mathcal N(0, I)$, $\sigma \in (0, 1]$, conditioned on a prompt $c$. Classifier-free guidance (\cfg{}) replaces the velocity by
\begin{equation}
  v = \vunc + w\,(\vcond - \vunc) = \vunc + w\,\Delta,
  \label{eq:cfg}
\end{equation}
where $\vcond = v_\theta(x_\sigma, \sigma, c)$, $\vunc = v_\theta(x_\sigma, \sigma, \varnothing)$, and $w$ is the guidance weight, tuned once at the training resolution ($w = 4$ for the models we use). We call $\vunc$ the \emph{base prediction} and $\Delta$ the \emph{guidance difference}. The model is trained on latents of side $N_0$ tokens and sampled at side $N = rN_0$ with a positional-encoding extrapolation method (dynamic NTK, YaRN or DyPE) that makes the attention well behaved at $r > 1$. Everything below is stated for square latents; the rectangular case follows by treating the two axes separately.

\paragraph{Frequency bands.}
Let $\mathcal F$ be the two-dimensional discrete Fourier transform over the token grid and write $B_{[a, b)}(x)$ for the band-pass of $x$ to spatial frequencies in $[a, b)$ cycles per image. A latent of side $N$ represents frequencies up to its Nyquist limit $N/2$. The \emph{native band} is $[0, N_0/2)$, the frequencies a training-resolution image can represent; the \emph{super-native band} is $[N_0/2, N/2)$, which the model has never produced during training.

\subsection{The native anchor}
\label{sec:anchor}

Section~\ref{sec:finding} shows that at $r > 1$ the error of the sampler lies in the native band of the base prediction, and that it is shared by $\vcond$ and $\vunc$. \reg{} therefore takes the native band of the prediction from a second evaluation of the model at the resolution where it is reliable.

Average-pool the current latent by $r$ to side $N_0$: $\tilde x = P_r x_\sigma = (1-\sigma)\,P_r x_0 + \sigma\,P_r \epsilon$. Pooling averages $r^2$ independent unit-variance noise samples, so $P_r\epsilon$ has standard deviation $1/r$, and $\tilde x$ is a valid noisy sample of the pooled clean latent at a \emph{lower} noise level. Rescaling to the model's convention $x_{\sigma'} = (1-\sigma')x_0 + \sigma'\epsilon'$ with unit-variance $\epsilon'$ gives
\begin{equation}
  x' = \frac{\tilde x}{(1-\sigma) + \sigma/r}, \qquad
  \sigma' = \frac{\sigma / r}{(1-\sigma) + \sigma / r}.
  \label{eq:sigma-prime}
\end{equation}
The anchor pass evaluates the model on $x'$ at $\sigma'$ with the native positional encoding, for both branches: $\vcond' = v_\theta(x', \sigma', c)$ and $\vunc' = v_\theta(x', \sigma', \varnothing)$. It costs $1/r^2$ of the tokens of the full pass, and because attention is quadratic in the token count, a small fraction of its time (Table~\ref{tab:cost}).

The anchored prediction is assembled in the space of the denoised estimate $\hat x_0 = x_\sigma - \sigma\,v$, where the two passes are directly comparable: the native band of $\hat x_0$ is taken from the anchor's estimate, upsampled to side $N$, and the rest from the full pass,
\begin{equation}
  \hat x_0^{\reg{}} = U_r\,B_{[0, N_0/2)}\big(\hat x_0'\big) + B_{[N_0/2, N/2)}\big(\hat x_0\big),
  \label{eq:assemble}
\end{equation}
with $U_r$ the band-limited upsampling by $r$, applied to the base prediction and to the guidance difference alike. The velocity used by the sampler is $v = (x_\sigma - \hat x_0^{\reg{}})/\sigma$ with the guidance difference weighted by the \emph{native} $w$. At $r = 1$ Eq.~\eqref{eq:sigma-prime} gives $\sigma' = \sigma$ and $x' = x_\sigma$, the anchor pass is the full pass, and Eq.~\eqref{eq:assemble} returns plain \cfg{}: the rule is equivariant to the resolution by construction, and nothing in it is tuned per resolution.

Anchoring only the guidance difference, which is what a reader of Section~\ref{sec:finding} might try first, does not work: the native band of the \emph{base} prediction carries the error, and leaving it in place gives results below plain \cfg{} at every weight at 4K (Section~\ref{sec:ablation}). The single-anchor rule of this subsection is, in flow-matching form, Upsample Guidance~\citep{ug2024}; we recover it from the band dissection rather than from a heuristic, and the two additions below are what make it hold at $r \ge 4$.

\subsection{The octave pyramid}
\label{sec:pyramid}

At $r = 4$ the native anchor supplies the band $[0, N_0/2)$ and the full pass the band $[N_0/2, 2N_0)$, and the lower half of the latter is still produced at a resolution four times native, where the model's band-limited behaviour is poor. \reg{} adds intermediate anchor passes at sides $N/2, N/4, \dots$, each with its own $\sigma'$ from Eq.~\eqref{eq:sigma-prime} with the corresponding pooling factor, and each supplying the band between its own Nyquist limit and that of the next coarser pass. A pass is included only while its side is at least $2N_0$, i.e.\ at least an octave above native: with $r = 3$ there is none, with $r = 4, 5, 6$ there is one (at side $N/2$), with $r = 8$ two. On Qwen-Image, whose 1328\,px native side does not divide the output sizes, the anchor passes run at 1024\,px (Section~\ref{sec:qwen}). Passes closer than an octave to native hurt (a $1.5\times$ pass at 3K costs $-0.55$ \hps{}, a $1.25\times$ pass at 5K $-0.6$; Section~\ref{sec:ablation}), which is what fixes the octave rule. The pyramid is the component that carries the preference gain over the single anchor at 4K ($+1.02$ \hps{}, 95\,\% CI $[0.74, 1.32]$) and takes the texture statistic \kid{} from 0.043 to 0.027 (Table~\ref{tab:ablation}).

\subsection{The super-native band}
\label{sec:super}

Frequencies above $N_0/2$ are produced only by the full pass, and the model has never seen them during training. Our first hypothesis was that guidance should be switched off there; it has the wrong sign (removing it adds speckle on all 6 pilot prompts, $-1.7$ \hps{}). Guidance in the super-native band suppresses the noise that the extrapolated positional encoding lets through, and more of it is better up to a plateau: on the guidance difference, \reg{} uses the weight $3w$ in $[N_0/2, N/2)$. The plateau is wide ($2w$--$4w$ at 4K and $3w$--$6w$ at 5K are within 0.2 \hps{} of each other), so the factor is a constant, not a tuned value. The term adds nothing to the preference score once the pyramid is present; what it buys is the last step of texture quality (\kid{} 0.027 to 0.023 at 4K, 0.054 to 0.038 at 5K) and, at 3K, robustness at low weights ($+1.0$ \hps{} at $w = 2$).

\subsection{The rule}
\label{sec:rule}

\begin{figure*}[t]
\centering
\includegraphics[width=\textwidth]{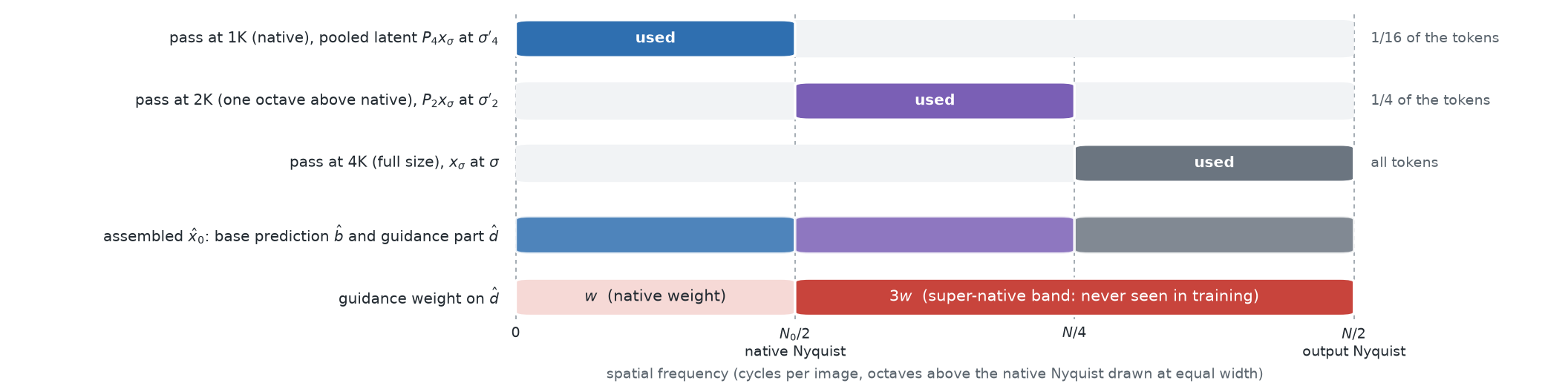}
\caption{One \reg{} step at 4K ($r = 4$). Each pass supplies the band of the denoised estimate in which it is closest to its training distribution: the native-resolution pass on the average-pooled latent supplies everything below the native Nyquist frequency, the pass one octave above supplies the next octave, and the full-resolution pass only the top octave. The guidance part of the assembled estimate is weighted with the native $w$ below the native Nyquist frequency and $3w$ above it. At 3K the middle pass is absent; at 5K and 6K the picture is the same with wider top bands.}
\label{fig:method}
\end{figure*}

Putting the three parts together, \reg{} at output side $N = rN_0$ and native weight $w$ is:
\begin{enumerate}
  \item one anchor pass at side $N_0$, at the noise level of Eq.~\eqref{eq:sigma-prime}, supplying the band $[0, N_0/2)$ of both the base prediction and the guidance difference;
  \item one further pass at each side $N/2^k \ge 2N_0$, supplying the band between its Nyquist limit and the next coarser one;
  \item the full pass for the remaining band, with the guidance difference weighted $w$ below $N_0/2$ and $3w$ above it.
\end{enumerate}
Figure~\ref{fig:method} shows the assembly at 4K and Algorithm~\ref{alg:reg} states one sampler step. Every quantity is derived from $r$ or $w$ except two fixed constants, the octave threshold and the factor 3, measured once (Section~\ref{sec:ablation}). The implementation is about 150 lines on top of the model's own sampling loop.

\begin{algorithm}[t]
\caption{One \reg{} step at output side $N = rN_0$, native weight $w$.}
\label{alg:reg}
\footnotesize
\begin{algorithmic}[1]
\Require noisy latent $x_\sigma$, noise level $\sigma$, prompt $c$
\State passes $\gets$ sides $\{N_0\} \cup \{N/2^k : N/2^k \ge 2N_0,\ k \ge 1\} \cup \{N\}$, in increasing order
\For{each side $M$ in passes, with pooling factor $q = N/M$}
  \State $\tilde x \gets P_q x_\sigma$;\quad $x' \gets \tilde x / ((1-\sigma) + \sigma/q)$;\quad $\sigma' \gets (\sigma/q) / ((1-\sigma) + \sigma/q)$ \Comment{Eq.~\eqref{eq:sigma-prime}; identity for $M = N$}
  \State $\vunc^{(M)} \gets v_\theta(x', \sigma', \varnothing)$;\quad $\Delta^{(M)} \gets v_\theta(x', \sigma', c) - \vunc^{(M)}$ \Comment{native positional encoding at $M = N_0$}
  \State $\hat b^{(M)} \gets x' - \sigma' \vunc^{(M)}$;\quad $\hat d^{(M)} \gets -\sigma' \Delta^{(M)}$ \Comment{base and guidance parts of $\hat x_0$}
\EndFor
\State $\hat b \gets \sum_M U_{N/M}\, B_{[\ell_M, M/2)}(\hat b^{(M)})$;\quad $\hat d \gets \sum_M U_{N/M}\, B_{[\ell_M, M/2)}(\hat d^{(M)})$ \Comment{$\ell_M$: Nyquist limit of the next coarser pass, $0$ for $M = N_0$}
\State $\hat x_0 \gets \hat b + w\, B_{[0, N_0/2)}(\hat d) + 3w\, B_{[N_0/2, N/2)}(\hat d)$ \Comment{native weight in the native band, $3w$ above it}
\State \Return $v = (x_\sigma - \hat x_0)/\sigma$ to the sampler's update
\end{algorithmic}
\end{algorithm} Its cost on Lumina-Image~2.0 is $+4\,\%$ time per image at 3K (no intermediate pass), $+14\,\%$ at 4K and $+11\,\%$ at 5K, with the peak memory of the plain pass (Table~\ref{tab:cost}).

\paragraph{What \reg{} does not do.}
It does not change the base model, the extrapolation method or the number of sampling steps, and it does not re-tune $w$. It also does not transfer perturbation guidance (PAG, SEG, TPG): their perturbation is defined over the token grid, and at $r > 1$ no rescaling of it that we tried recovers the gain it gives at native resolution (Section~\ref{sec:ablation}).

\section{Experiments}
\label{sec:experiments}

\paragraph{Setup.}
Lumina-Image~2.0 (2.6B parameters, trained at 1024$^2$, real \cfg{}) is the development model; Qwen-Image (20B, native side 1328) the second. Both run through our own sampling loop, checked to be bit-identical to the reference pipelines at native resolution, with dynamic NTK extrapolation of the rotary position encoding unless stated; this is the NTK branch of DyPE~\citep{dype2025} with its time schedule, ported to both models, and ``dynamic YaRN'' below is DyPE's default YaRN branch, so every result here is \reg{} or plain \cfg{} on top of DyPE. Prompts are 200 Aesthetic-4K captions and single-subject prompts for the 1K/2K sweep, 100 at 3K to 6K, with the same prompt and seed in every cell of a comparison. We report \hps{}v2.1 and \ir{} (learned human-preference predictors, computed on a 1024-px downscale), CLIP score, patch-CLIP and \kid{} on 1024-px patches against 2K references, the fraction of single-subject images with a duplicated or missing subject (OWL-ViT), and a speckle statistic. Differences between methods are paired over prompts with bootstrap 95\,\% confidence intervals (10{,}000 resamples). Lumina-Image~2.0 is sampled with 30 steps and its fixed time shift of 6; Qwen-Image with 50 steps and its dynamic shift (capped at its 3K value in the 4K comparison, stock otherwise; Section~\ref{sec:qwen}); guidance is applied over the whole trajectory except where a truncated interval is stated. Scorers: \hps{}v2.1~\citep{hpsv2}, \ir{}~\citep{imagereward}, CLIP ViT-L/14~\citep{clip,openclip}, KID~\citep{kid} on patches, OWL-ViT~\citep{owlvit} for the subject counts.

\subsection{Main results}
\label{sec:main}

Table~\ref{tab:main} compares \reg{} at the native weight with plain \cfg{} at the native weight and at the best weight of a sweep over $w \in \{2, 3, 4, 5, 6, 8, 10, 12, 16\}$ at each size up to 4K; at 5K and 6K, and on Qwen-Image at 5K, fewer weights were run and 16 is the best of those (16 in every row).

\begin{table*}[t]
\centering\footnotesize\setlength{\tabcolsep}{4pt}
\resizebox{\textwidth}{!}{\begin{tabular}{llrrrrrrl}
\toprule
Model, size & Method & $n$ & \hps{} & \ir{} & CLIP & \kid{} & dup.\ & REG $-$ row, \hps{} [95\,\% CI] \\
\midrule
Lumina-Image 2.0, 3K & plain CFG, $w=4$ & 100 & 22.0 & 0.07 & 34.2 & 0.050 & 8\,\% & $+9.0$ [7.9, 10.2] \\
 & plain CFG, $w=16$ (best swept) & 100 & 29.7 & 1.20 & 36.8 & 0.015 & 6\,\% & $+1.4$ [1.0, 1.8] \\
 & REG, $w=4$ & 100 & \textbf{31.1} & \textbf{1.39} & \textbf{37.7} & \textbf{0.015} & \textbf{2\,\%} &  \\
\midrule
Lumina-Image 2.0, 4K & plain CFG, $w=4$ & 100 & 13.9 & -1.28 & 23.0 & 0.150 & 0\,\% & $+16.1$ [14.8, 17.5] \\
 & plain CFG, $w=16$ (best swept) & 100 & 26.6 & 0.56 & 35.0 & 0.038 & 8\,\% & $+3.4$ [2.8, 4.1] \\
 & REG, $w=4$ & 100 & \textbf{30.1} & \textbf{1.32} & \textbf{37.4} & \textbf{0.023} & \textbf{4\,\%} &  \\
\midrule
Lumina-Image 2.0, 5K & plain CFG, $w=4$ & 100 & 8.2 & -2.14 & 13.0 & 0.244 & 0\,\% & $+21.6$ [20.6, 22.5] \\
 & plain CFG, $w=16$ (best swept) & 100 & 21.8 & -0.20 & 31.7 & 0.099 & 8\,\% & $+7.9$ [6.9, 9.0] \\
 & REG, $w=4$ & 100 & \textbf{29.7} & \textbf{1.28} & \textbf{37.4} & \textbf{0.038} & \textbf{0\,\%} &  \\
\midrule
Lumina-Image 2.0, 6K$^\ddagger$ & plain CFG, $w=16$ (best swept) & 100 & 14.2 & -1.41 & 22.9 & 0.168 & 0\,\% & $+15.2$ [13.9, 16.5] \\
 & REG, $w=4$ & 100 & \textbf{29.4} & \textbf{1.30} & \textbf{37.5} & \textbf{0.062} & \textbf{4\,\%} &  \\
\midrule
Qwen-Image, 3K & plain CFG, $w=4$ & 50 & 24.7 & 0.68 & 35.5 & 0.044 & 16\,\% & $+4.5$ [3.5, 5.6] \\
 & plain CFG, $w=16$ (best swept) & 50 & 26.7 & 0.75 & 35.9 & 0.017 & 24\,\% & $+2.5$ [1.6, 3.5] \\
 & REG, $w=4$ & 50 & \textbf{29.2} & \textbf{1.27} & \textbf{36.6} & \textbf{0.014} & \textbf{4\,\%} &  \\
\midrule
Qwen-Image, 4K$^\dagger$ & plain CFG, $w=4$ & 50 & 24.7 & 0.53 & 35.2 & 0.068 & 8\,\% & $+4.2$ [2.9, 5.5] \\
 & plain CFG, $w=16$ (best swept) & 50 & 28.3 & 1.03 & 36.2 & 0.019 & 4\,\% & $+0.7$ [-0.0, 1.4] \\
 & REG, $w=4$ & 50 & \textbf{29.0} & \textbf{1.28} & \textbf{36.6} & \textbf{0.021} & \textbf{0\,\%} &  \\
\midrule
Qwen-Image, 5K$^\ast$ & plain CFG, $w=4$ & 50 & 15.2 & -1.01 & 27.7 & 0.212 & 0\,\% & $+11.6$ [9.5, 13.6] \\
 & plain CFG, $w=16$ & 50 & 22.4 & 0.01 & 33.9 & 0.087 & 4\,\% & $+4.4$ [2.9, 6.1] \\
 & REG, $w=4$ & 50 & \textbf{26.8} & \textbf{1.05} & \textbf{35.8} & \textbf{0.075} & \textbf{4\,\%} &  \\
\bottomrule
\end{tabular}
}
\caption{\reg{} against plain \cfg{} at the native weight and at the best swept weight, same prompts and seeds. \hps{} $\times 100$; CLIP $\times 100$; dup.\ = single-subject images with a duplicated subject. The last column is the paired \hps{} difference between \reg{} and that row. $^\dagger$Qwen's dynamic timestep shift capped at its 3K value for every method (Section~\ref{sec:qwen}). $^\ast$Qwen's stock (uncapped) shift for every method. $^\ddagger$At 6K plain \cfg{} was run at the re-tuned weight only.}
\label{tab:main}
\end{table*}

\begin{figure}[t]
\centering
\includegraphics[width=\columnwidth]{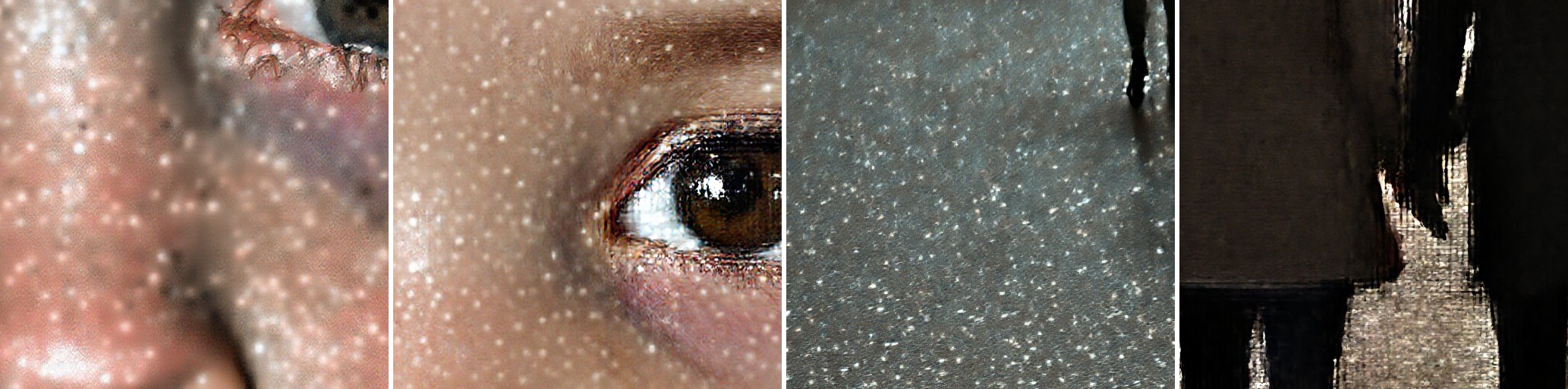}
\caption{512-px crops at 1:1 from 6K images (one image pixel per crop pixel). Left pair: plain \cfg{} at $w = 16$ and \reg{} at $w = 4$ on the portrait prompt of Figure~\ref{fig:teaser}'s first row; right pair: the same on the night-street prompt. Plain \cfg{} has lost the subject in both; \reg{} keeps it, with a residual pixel-scale speckle that the patch statistics measure.}
\label{fig:crops6k}
\end{figure}

\begin{figure*}[t]
\centering
\includegraphics[width=\textwidth]{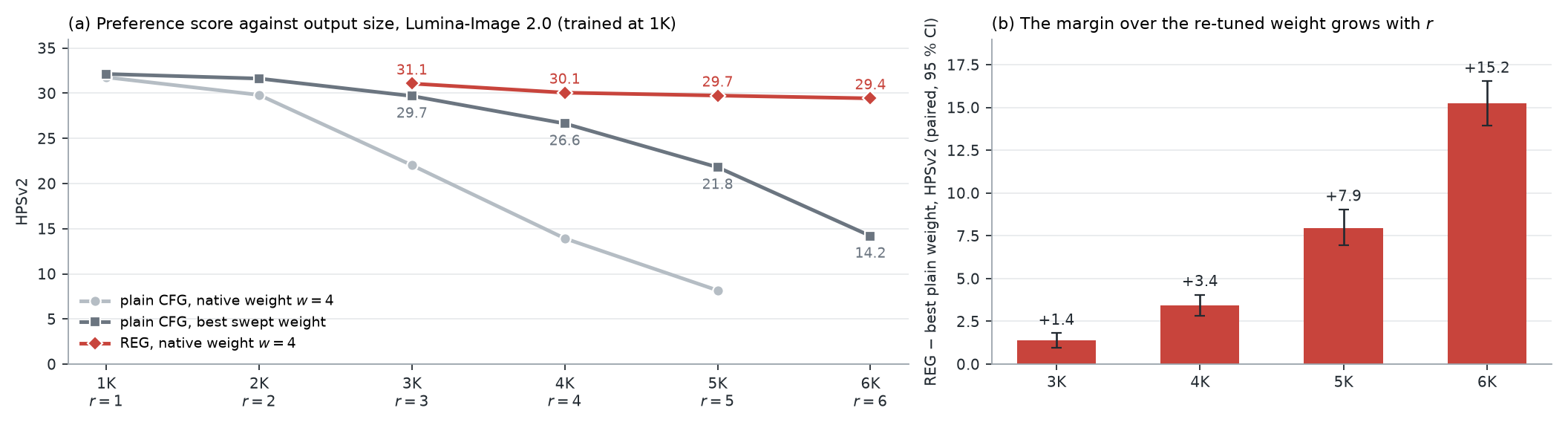}
\caption{Lumina-Image~2.0 from its training resolution to 6K. (a)~\hps{} of plain \cfg{} at the native weight, plain \cfg{} at the best weight of the sweep at each size (16 from 3K up), and \reg{} at the native weight (at $r = 1$ \reg{} is plain \cfg{}). (b)~Paired difference between \reg{} and the best plain weight on the same 100 prompts and seeds, with 95\,\% bootstrap intervals.}
\label{fig:scaling}
\end{figure*}

\paragraph{Lumina-Image 2.0.}
Figure~\ref{fig:scaling} plots the main table against the output size. At the native weight, plain \cfg{} loses 10, 18 and 24 \hps{} from the native score at 3K, 4K and 5K; \reg{} at the same weight loses 0.7, 1.7 and 2.0, and is above the best re-tuned weight at every size, by $+1.4$ [1.0, 1.8], $+3.4$ [2.8, 4.1] and $+7.9$ [6.9, 9.0] \hps{}, on 76, 92 and 100\,\% of prompts (100 prompts at every size). \ir{} and CLIP agree at every size, and the texture statistic does too: \kid{} of \reg{} is below the best plain weight's at 4K (0.023 vs 0.038) and 5K (0.038 vs 0.099) and equal at 3K (0.015), where plain \cfg{} at $w = 16$ has already pushed it to the floor. The re-tuned weight buys its score with repetition: 6--8\,\% of single-subject images at $w = 16$ show a duplicated subject against 0--4\,\% for \reg{}, and at 5K the native plain weight leaves the subject out of 60\,\% of them. \reg{} at 5K is within 0.4 \hps{} of \reg{} at 4K on the same prompts; the residual at 5K is texture (\kid{} 0.038 vs 0.023), not layout. At 6K ($r = 6$, the largest size that fits on one 32\,GB card) the re-tuned plain weight has itself collapsed: 14.2 \hps{}, \ir{} $-1.41$, CLIP 22.9, and the subject missing from 36\,\% of single-subject images. \reg{} at the native weight gives 29.4 \hps{}, 1.30 \ir{} and 37.5 CLIP, within 0.3 \hps{} of its 5K cell, ahead of the plain weight by $+15.2$ [13.9, 16.5] \hps{}, $+2.7$ [2.5, 2.9] \ir{} and $+14.5$ [12.5, 16.5] CLIP, on 100, 100 and 94\,\% of prompts. Its \kid{} rises to 0.062 (from 0.038 at 5K), so the texture residual keeps growing with $r$ while the layout does not; plain \cfg{} is at 0.168. Figure~\ref{fig:crops6k} shows what the residual is: at 6K a white speckle at the pixel scale remains in \reg{}'s output (1.2\,\% of pixels by the statistic of Section~\ref{sec:finding}), fine enough to be invisible at any viewing size short of 1:1 and invisible to the downscaled scorers, but present.

\paragraph{Weight curves.}
Figure~\ref{fig:sweep} overlays the \reg{} weight curves on the sweep. At 3K the curve spans 2.1 \hps{} from $w = 2$ to $w = 8$ (29.7, 31.1, 31.8) against 15 for plain \cfg{}; at 4K it spans 1.9 (29.2, 30.4, 31.0, on 50 prompts) against 13.5 for plain \cfg{} from $w = 3$ to $w = 8$. The sensitivity to the weight is back at its native value, which is the operational meaning of ``no re-tuning'': any weight that is reasonable at 1K is reasonable at 4K.

\paragraph{Extrapolation method.}
Under dynamic YaRN (DyPE's default branch) instead of dynamic NTK, \reg{} at 4K scores the same on the 100 prompts: 30.2 against 30.1 \hps{}, 1.31 against 1.32 \ir{}, 37.4 CLIP under both, \kid{} 0.018 against 0.023. Plain \cfg{} at the native weight fails under both (19.5 and 13.9 \hps{}). Re-tuning helps plain \cfg{} less under YaRN than under NTK: $w = 16$ reaches 25.4 \hps{} (26.6 under NTK) and is still the better weight ($+0.9$ [0.2, 1.6] over $w = 8$ on 50 prompts), so the margin of \reg{} over the re-tuned weight is $+4.8$ [4.2, 5.4] \hps{} (\reg{} higher on 97\,\% of prompts), $+0.82$ [0.65, 1.00] \ir{} and $+2.3$ [1.6, 3.1] CLIP, against $+3.4$ \hps{} under NTK. The strong weight also repeats the subject under YaRN: 68\,\% of single-subject images have a duplicate at $w = 16$ and 36\,\% at $w = 4$, against 12\,\% for \reg{} (4\,\% for \reg{} under NTK, so YaRN costs \reg{} some duplicates as well). Once the base is anchored, the extrapolation method is a second-order choice for preference and alignment.

\begin{figure}[t]
\centering
\includegraphics[width=\columnwidth]{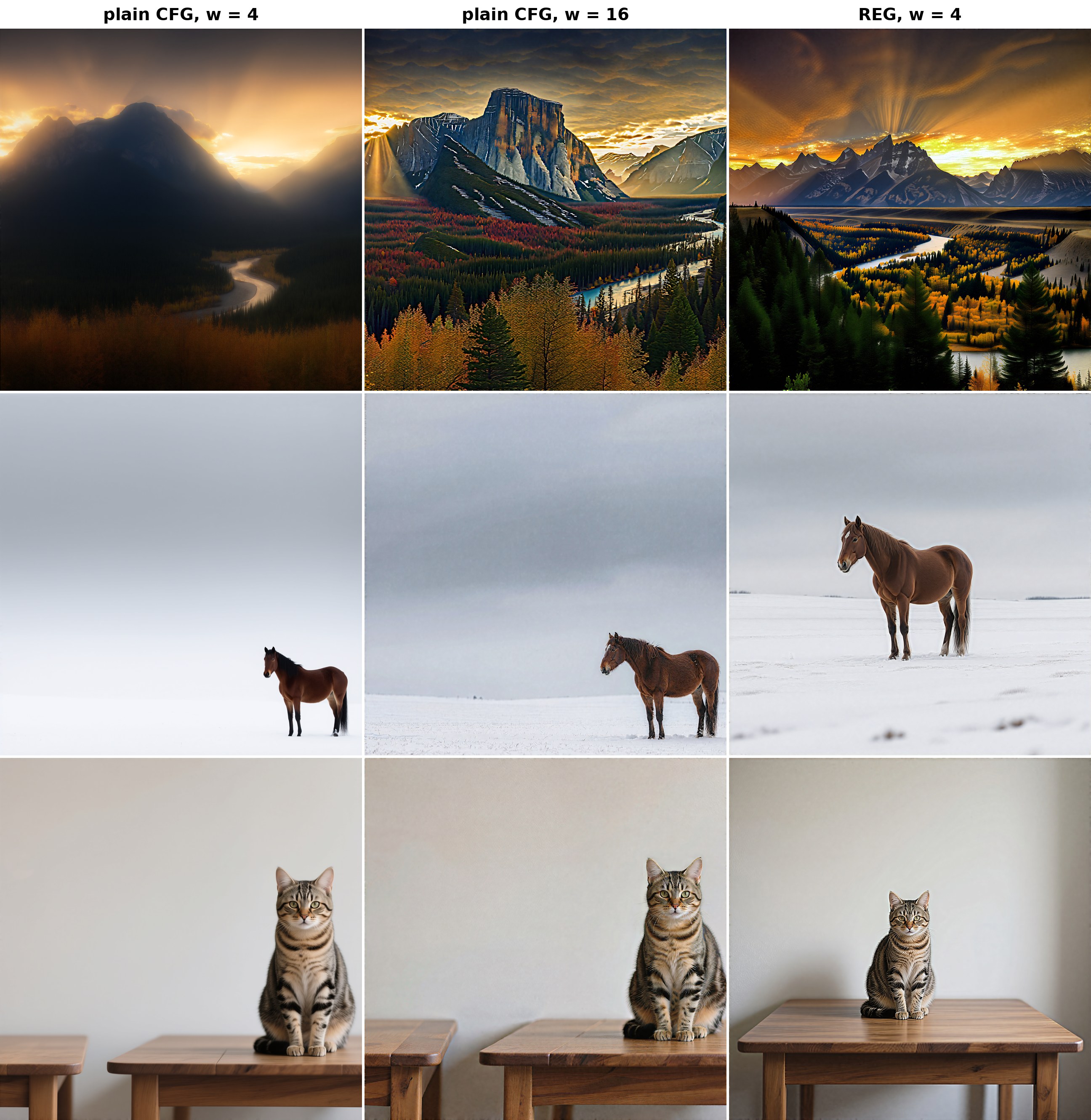}
\caption{Qwen-Image at 3K on the three prompts whose \reg{}-versus-re-tuned \hps{} gap is closest to the median of the 50: plain \cfg{} at the native weight is washed out or off-centre, the re-tuned weight over-contrasted, \reg{} keeps the native look.}
\label{fig:qwen}
\end{figure}

\paragraph{Qwen-Image.}
At 3K (Figure~\ref{fig:qwen}) \reg{} is $+4.5$ [3.5, 5.6] \hps{} over the native weight and $+2.5$ [1.6, 3.5] over the best swept weight, with a third of the \kid{} and 4\,\% duplicated subjects against 16\,\% ($w = 4$) and 24\,\% ($w = 16$): on this model the strong plain weight repeats more, not less. The 4K and 5K cells are discussed in Section~\ref{sec:qwen}.

\subsection{Ablation}
\label{sec:ablation}

\begin{table}[t]
\centering\footnotesize
\resizebox{\columnwidth}{!}{\begin{tabular}{lrrrrr}
\toprule
4K, $n=100$ & \hps{} & \ir{} & CLIP & patch-CLIP & \kid{} \\
\midrule
plain CFG, $w=4$ & 13.9 & -1.28 & 23.0 & 13.3 & 0.150 \\
plain CFG, $w=16$ & 26.6 & 0.56 & 35.0 & 21.1 & 0.038 \\
single anchor (UG form) & 28.9 & 1.37 & 37.4 & 20.4 & 0.043 \\
+ pyramid & 30.0 & 1.35 & 37.5 & 23.6 & 0.027 \\
+ super-native $3w$ & 29.7 & 1.34 & 37.2 & 22.6 & 0.027 \\
+ both (REG) & 30.1 & 1.32 & 37.4 & 23.8 & 0.023 \\
\bottomrule
\end{tabular}
}
\caption{Components at 4K on Lumina-Image~2.0, $n = 100$. The pyramid carries the preference gain over the single anchor ($+1.02$ \hps{} [0.74, 1.32]); the super-native term adds the last step of texture quality.}
\label{tab:ablation}
\end{table}

Table~\ref{tab:ablation} adds the components to the single anchor at 4K, paired on the same 100 prompts. The pyramid carries the preference gain ($+1.02$ \hps{} [0.74, 1.32], above on 75\,\%), keeps \ir{} ($-0.02$ [$-0.06$, 0.02]), and takes \kid{} from 0.043 to 0.027. The super-native term alone gives $+0.8$ \hps{} [0.6, 1.0] and the same \kid{}; added to the pyramid it changes \hps{} by $+0.11$ [$-0.05$, 0.28] and \kid{} from 0.027 to 0.023, at an \ir{} cost of $-0.03$ [$-0.06$, $-0.01$]. The two are therefore not additive at this scale: the pyramid does the preference work and the super-native term the last of the texture work, which is what the crops show (the residual white speckle on fur and spray). At 5K the same holds, with a larger texture effect (\kid{} 0.054 to 0.038, duplicated subjects 4\,\% to 0\,\%, $+0.4$ \hps{} [0.3, 0.6]).

\paragraph{The octave rule.}
Intermediate passes help when they are at least an octave above native and hurt when closer. At 4K the pass at $2\times$ native gives $+1.0$ \hps{}; at 3K a pass at $1.5\times$ native gives $-0.55$ (and the 3K cell of the rule has none); at 5K a second pass at $1.25\times$ native on top of the $2.5\times$ one gives $-0.6$ \hps{}, $-1.0$ CLIP and worse \kid{} (0.041 vs 0.034). A pass that is nearly native replaces a band the model already produces well with a lower-resolution version of it.

\paragraph{The super-native weight.}
Removing guidance above the native Nyquist frequency, the first hypothesis, adds speckle on 6 of 6 pilot prompts ($-1.7$ \hps{}, \kid{} 0.10); adding it helps up to a plateau: weights $2w$, $3w$, $4w$ at 4K and $3w$, $4w$, $6w$ at 5K are within 0.2 \hps{} of each other, $2w$ at 5K is 0.2 lower with worse \kid{} (0.051 vs 0.034), and $6w$ over-sharpens by eye. At 3K the term's effect is at the low-weight end ($+1.0$ \hps{} [0.8, 1.2] at $w = 2$, $+0.2$ at $w = 4$). The constant $3w$ is on the plateau at every size.

\paragraph{Anchoring the difference only.}
Replacing the native band of $\Delta$ alone (the base prediction left at full resolution) is below plain \cfg{} at every weight at 4K; this is the experiment that separates a base-prediction error from a guidance error (Section~\ref{sec:finding}).

\paragraph{Perturbation guidance does not transfer.}
PAG at its 1K-calibrated setting does not rescue plain \cfg{} at 4K (15 \hps{}) and over-perturbs the \reg{} base ($-3.9$ \hps{} on 6 of 6 prompts); shrinking its scale to 1 and 0.5 only approaches the no-PAG result ($-1.8$, $-0.9$), with worse \kid{} and more speckle at every scale. The anchored \cfg{} weight transfers across resolution; a perturbation defined over the token grid does not, and no rescaling of it that we tried recovers its native gain.

\subsection{Cost}

Table~\ref{tab:cost} gives the measured time and peak memory. The anchor pass is $1/r^2$ of the tokens: the single anchor costs 3\,\% at 3K, and the rule there, which has no intermediate pass, 4\,\%. The intermediate pass at 4K and above has a quarter of the tokens (a sixteenth of the attention cost); with it \reg{} costs 14\,\% at 4K and 11\,\% at 5K. Peak memory is that of the plain full-resolution pass at every size, so whatever fits for plain \cfg{} fits for \reg{}; a 6K image takes 26.7\,GB and 52 minutes on one 32\,GB card (timed with an extra pass at $1.5\times$ native that the rule omits, which adds about 2\,\% at 5K).

\begin{table}[t]
\centering\footnotesize
\resizebox{\columnwidth}{!}{\begin{tabular}{lrrrr}
\toprule
Lumina-Image 2.0, $w=4$ & 3K & 4K & 5K & 6K \\
\midrule
plain CFG, s/image & 287\,s & 697\,s & 1466\,s & -- \\
single anchor, s/image & 295\,s & 696\,s & -- & -- \\
REG, s/image & 299\,s & 794\,s & 1623\,s & 3142\,s \\
peak memory & 14.1\,GB & 17.4\,GB & 21.5\,GB & 26.7\,GB \\
\bottomrule
\end{tabular}
}
\caption{Seconds per image and peak memory on one RTX~5000 Ada (32\,GB), 30 steps. \reg{} is the rule as stated at each size, except at 6K, where only the variant with an extra pass at $1.5\times$ native was timed.}
\label{tab:cost}
\end{table}

\subsection{Qwen-Image}
\label{sec:qwen}

Qwen-Image's native side is 1328 px, so at 4K ($r = 3.1$) a pass at half the output size would be $1.5\times$ native and the rule as written has no intermediate pass; the 4K cell is the single anchor with the super-native term. Two things differ from Lumina. First, Qwen's dynamic timestep shift is linear in the token count with no cap ($\mu = 2.35$ at 3K, 3.79 at 4K), and at $\mu = 3.79$ only 2 of 50 steps fall below $\sigma = 0.5$: the fine detail is painted in too few steps, and every method's 4K images are painterly, with edge halos. A one-change ablation on 12 prompts traced the texture to the schedule (capping $\mu$ at the 3K value takes \reg{}'s \kid{} from 0.028 to 0.019 with \hps{}, \ir{} and CLIP unchanged), so we cap it for every method; the comparison under the stock schedule, which favours \reg{} by $+1.7$ [0.8, 2.5] \hps{} over the best plain weight, is in the appendix, with the caveat that part of that margin is \reg{} tolerating a poor schedule better than the baseline. Second, under the capped schedule the strong plain weight gains more than \reg{} does, and the two tie: $+0.7$ [$-0.02$, 1.44] \hps{} (\reg{} above on 56\,\%), CLIP and \kid{} within noise, with \reg{} ahead on \ir{} ($+0.25$ [0.09, 0.41]) and on duplicated subjects (0\,\% vs 4\,\%). Against the native weight it is $+4.2$ [2.9, 5.5]. On this model at this size the claim is that the native weight needs no re-tuning, not that it beats the re-tuned one.

At 5K ($r = 3.9$) the comparison was run under the stock schedule for every method ($\mu = 5.65$, uncapped), on the same 50 prompts and seeds. \reg{} is ahead of plain \cfg{} at $w = 16$ by $+4.4$ [2.9, 6.1] \hps{} (above on 78\,\% of prompts), $+1.05$ [0.72, 1.40] \ir{} and $+1.9$ [0.2, 3.8] CLIP, with lower \kid{} (0.075 vs 0.087) and no image missing its subject (8\,\% at $w = 16$, 44\,\% at $w = 4$); against the native weight it is $+11.6$ [9.5, 13.6]. The caveat of the stock-schedule comparison at 4K applies: part of the margin may be \reg{} tolerating the uncapped shift better than plain \cfg{} does, and the capped-schedule comparison at 5K has not been run. Two implementation details hold for the Qwen cells. Average pooling needs an integer factor, so the anchor passes run at 1024\,px (factor $N/1024$) rather than at the 1328\,px native side. And the 5K cell includes the intermediate pass at $N/2 = 2560$\,px, which is an octave above the 1024\,px anchor but $1.93\times$ the native side, at the edge of the octave rule as stated in Section~\ref{sec:pyramid}.

\subsection{Prompt adherence}
\label{sec:drawbench}

The grid prompts are long captions. DrawBench~\citep{drawbench2022} has 200 short prompts in 11 categories (colours, counting, positional relations, text, misspellings, rare words, conflicting content), on which guidance does more of the work. Table~\ref{tab:drawbench} reports plain \cfg{} at the native weight, at the best swept weight, and \reg{} at 4K on Lumina-Image~2.0, one image per prompt. Paired over the 200 prompts, \reg{} is $+6.6$ \hps{} [5.8, 7.4] (above on 94\,\%), $+1.39$ \ir{} [1.20, 1.59] and $+7.6$ CLIP [6.6, 8.8] over the best plain weight, and ahead in every category on all three scores. The margin is twice the one on the aesthetic captions because plain \cfg{} degrades more on these prompts (20.5 \hps{} at $w = 16$ against 26.6) while \reg{} degrades less (27.1 against 30.1). The categories that are hard for every method stay hard in level: rare words score lowest for both and gain least ($+2.2$), and misspellings stay low even though they gain most ($+8.6$, from 10.6 to 19.3); the other nine categories gain 4.8 to 8.1. The same 200 prompts on Qwen-Image at 3K (its 4K cell is a tie on the aesthetic captions, Section~\ref{sec:qwen}) give the same picture: \reg{} at $w = 4$ is $+5.4$ \hps{} [4.9, 6.0] over the best plain weight (above on 95\,\% of prompts), $+0.88$ \ir{} [0.75, 1.01] and $+2.5$ CLIP [1.7, 3.2], ahead in all eleven categories, with the largest margins again on counting ($+6.6$), rare words ($+7.1$) and conflicting prompts ($+6.8$). On short, instruction-like prompts the resolution dependence of the guidance optimum costs plain \cfg{} more than on long captions, on both models.

\begin{figure*}[t]
\centering
\includegraphics[width=\textwidth]{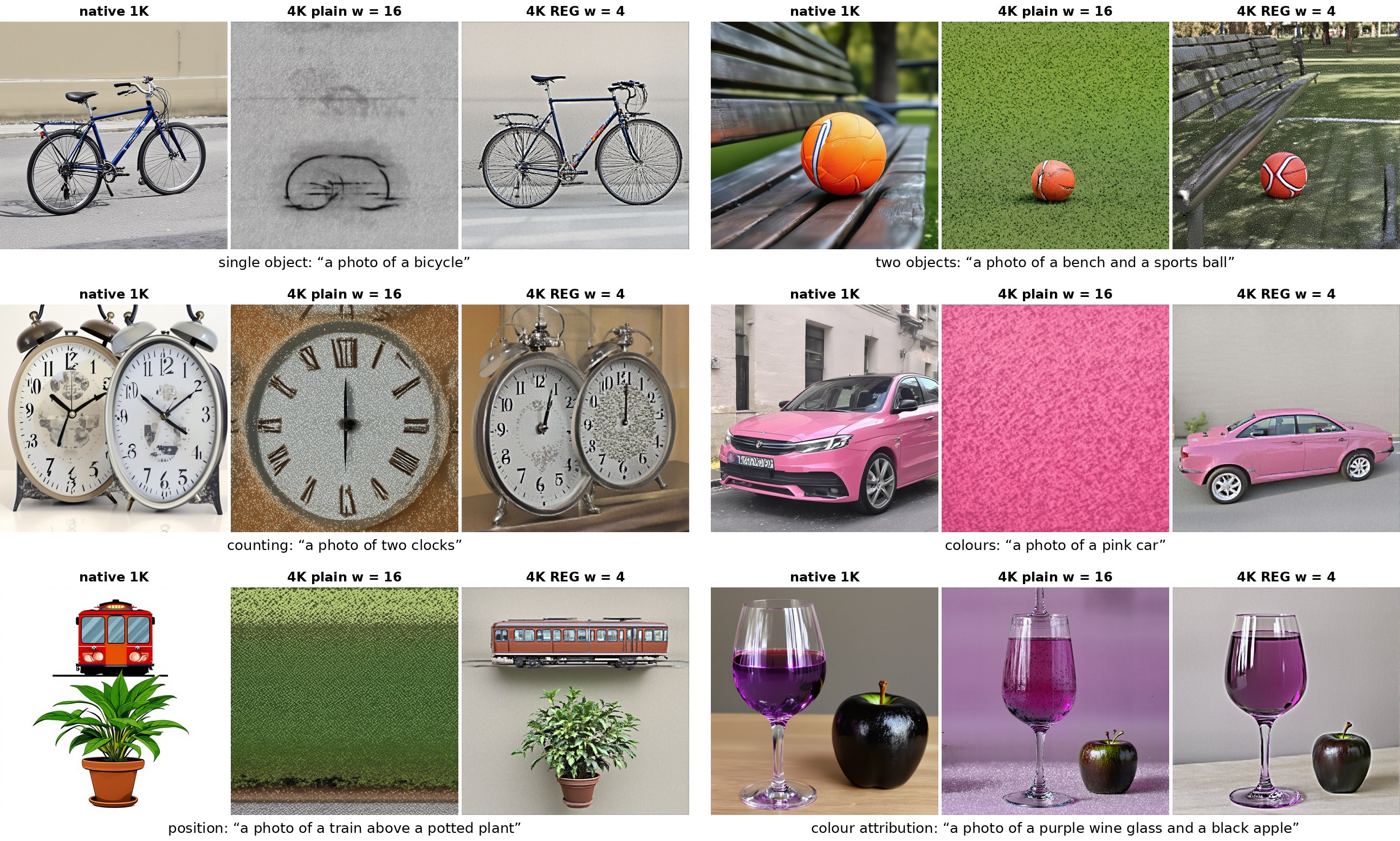}
\caption{GenEval, one prompt per task: the lowest-index prompt for which the evaluator passes the native 1K image, fails plain \cfg{} at 4K ($w = 16$) and passes \reg{} at 4K. Plain \cfg{} loses the object to texture in four of the six; in the last triple it fails on the colour of the apple.}
\label{fig:geneval}
\end{figure*}

\paragraph{GenEval.} The scorers above are learned preferences. GenEval~\citep{geneval2023} checks the prompt with an object detector instead: 553 prompts in six tasks (one object, two objects, counting, colours, position, colour attribution), each image passed or failed by a Mask2Former detector and a CLIP colour classifier on a 1024-px downscale. Table~\ref{tab:geneval} gives the result on Lumina-Image~2.0, one image per prompt with the same seeds throughout: the model at its native 1K resolution and native weight as the reference (0.72 overall; the published figure is 0.73), and at 4K plain \cfg{} at the best swept weight against \reg{} at the native weight. At 4K plain \cfg{} falls to 0.24 and \reg{} holds 0.68, leading on every task; paired over the prompts \reg{} gets 258 prompts right that plain \cfg{} fails and loses 17 the other way, and the preference scorers on the same images agree ($+8.7$ \hps{} [8.3, 9.2], above on 97\,\%; $+1.95$ \ir{}; $+9.5$ CLIP). Against the native reference \reg{} at 4K is $-0.04$ [$-0.08$, $-0.00$] overall, with no task outside its interval, where plain \cfg{} is $-0.48$ [$-0.52$, $-0.43$]. The two-object task, where plain \cfg{} at 4K drops or duplicates subjects (Section~\ref{sec:main}), is where its loss is largest ($-0.70$), followed by colours ($-0.53$); position, the hardest task for the model at any resolution, stays low for all three. At 4K, then, the re-tuned plain weight produces an image the detector recognises as the prompt one time in four, and \reg{} brings that back to within four points of native. Figure~\ref{fig:geneval} shows one prompt per task, chosen by rule, and Figure~\ref{fig:failures} in Section~\ref{sec:limitations} the prompts \reg{} loses.

\begin{table}[t]
\centering\footnotesize
\resizebox{\columnwidth}{!}{\begin{tabular}{lrrrrr}
\toprule
 & & 1K (native) & \multicolumn{3}{c}{4K} \\
\cmidrule(lr){3-3}\cmidrule(lr){4-6}
Task & $n$ & plain $w=4$ & plain $w=16$ & \textbf{REG $w=4$} & $\Delta$ [95\,\% CI] \\
\midrule
Single object & 80 & 1.00 & 0.49 & \textbf{0.96} & $+0.48$ [0.36, 0.59] \\
Two objects & 99 & 0.90 & 0.20 & \textbf{0.85} & $+0.65$ [0.55, 0.75] \\
Counting & 80 & 0.65 & 0.19 & \textbf{0.55} & $+0.36$ [0.23, 0.50] \\
Colours & 94 & 0.86 & 0.33 & \textbf{0.84} & $+0.51$ [0.40, 0.62] \\
Position & 100 & 0.32 & 0.09 & \textbf{0.31} & $+0.22$ [0.12, 0.32] \\
Colour attribution & 100 & 0.58 & 0.16 & \textbf{0.56} & $+0.40$ [0.29, 0.50] \\
\midrule
Overall & 553 & 0.72 & 0.24 & \textbf{0.68} & $+0.44$ [0.39, 0.48] \\
\bottomrule
\end{tabular}
}
\caption{GenEval on Lumina-Image~2.0: fraction of prompts the official evaluator marks correct, per task and overall (mean of tasks), one image per prompt with the same seeds; the native 1K column is the model at its training resolution and native weight, $\Delta$ the paired 4K difference (\reg{} minus plain $w=16$) with a 95\,\% bootstrap interval over prompts.}
\label{tab:geneval}
\end{table}

\begin{table}[t]
\centering\footnotesize
\resizebox{\columnwidth}{!}{\begin{tabular}{lrrrrrr}
\toprule
 & & \multicolumn{3}{c}{Lumina-Image 2.0, 4K} & \multicolumn{2}{c}{Qwen-Image, 3K} \\
\cmidrule(lr){3-5}\cmidrule(lr){6-7}
Category & $n$ & plain $w=4$ & plain $w=16$ & \textbf{REG $w=4$} & plain $w=16$ & \textbf{REG $w=4$} \\
\midrule
Colors & 25 & 11.4 & 21.7 & \textbf{28.7} & 25.9 & \textbf{30.9} \\
Conflicting & 10 & 9.5 & 22.2 & \textbf{30.1} & 26.9 & \textbf{33.8} \\
Counting & 19 & 8.0 & 24.1 & \textbf{29.8} & 25.6 & \textbf{32.2} \\
DALL-E & 20 & 10.9 & 22.3 & \textbf{27.1} & 23.5 & \textbf{28.1} \\
Descriptions & 20 & 8.9 & 16.3 & \textbf{23.2} & 19.4 & \textbf{25.0} \\
Gary Marcus et al. & 10 & 7.7 & 22.2 & \textbf{27.9} & 25.8 & \textbf{31.0} \\
Misspellings & 10 & 10.7 & 10.6 & \textbf{19.3} & 17.4 & \textbf{21.8} \\
Positional & 20 & 9.3 & 22.8 & \textbf{28.7} & 26.2 & \textbf{31.9} \\
Rare Words & 7 & 13.6 & 13.4 & \textbf{15.5} & 15.2 & \textbf{22.3} \\
Reddit & 38 & 9.8 & 21.7 & \textbf{29.9} & 27.3 & \textbf{31.7} \\
Text & 21 & 7.4 & 19.3 & \textbf{26.0} & 24.2 & \textbf{30.4} \\
\midrule
All & 200 & 9.6 & 20.5 & \textbf{27.1} & 24.3 & \textbf{29.8} \\
\bottomrule
\end{tabular}
}
\caption{DrawBench, \hps{} per category: Lumina-Image~2.0 at 4K and Qwen-Image at 3K, one image per prompt (CLIP for Lumina in the appendix). $w = 4$ is the native weight; $w = 16$ the best swept weight.}
\label{tab:drawbench}
\end{table}

\subsection{Baselines beyond plain guidance}
\label{sec:baselines}

\paragraph{Upsample Guidance.} The single-anchor row of Table~\ref{tab:ablation} is Upsample Guidance in flow-matching form, run on the same prompts; \reg{} is $+1.1$ \hps{} [0.8, 1.5] above it on the 100 prompts with half the \kid{}.

\begin{figure}[t]
\centering
\includegraphics[width=\columnwidth]{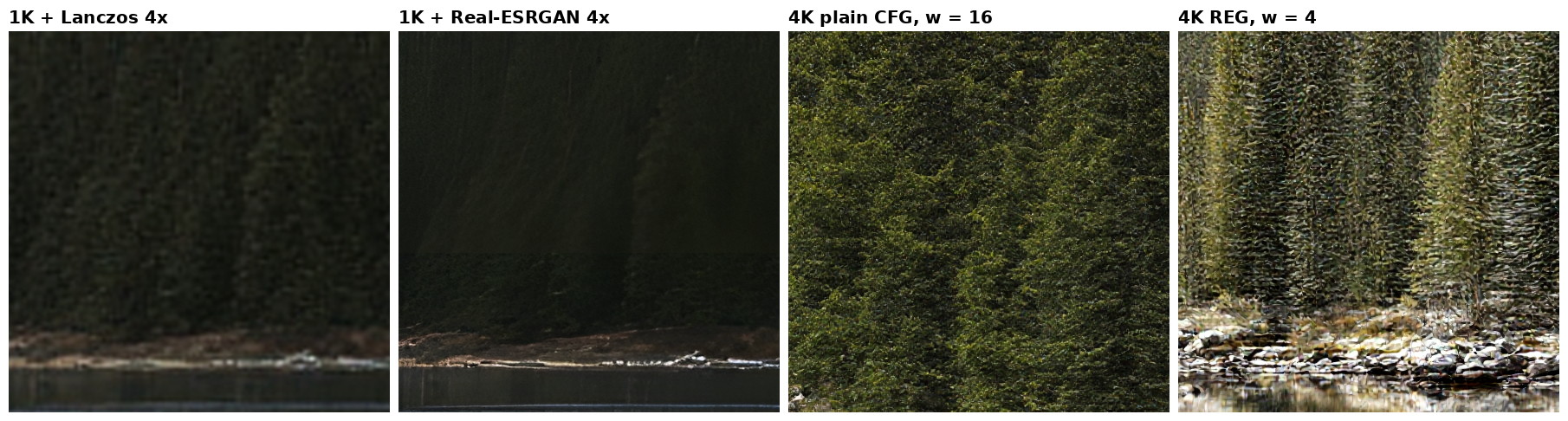}
\caption{The same 440-px region at 1:1 of a 4096$^2$ output (lake prompt, seed 24): the 1K image upscaled by Lanczos and by Real-ESRGAN, plain \cfg{} at $w = 16$, and \reg{}. The downscaled scorers rank the first two highest.}
\label{fig:upscale}
\end{figure}

\paragraph{Generate at 1K, then upscale.} The cheapest way to a 4K file is to sample at the native resolution and upscale. Table~\ref{tab:baselines} compares the native-weight 1K image upscaled $4\times$ by Lanczos and by Real-ESRGAN with the 4K samplers. On the downscaled preference scorers the upscaled images are the best images in the paper: $+1.9$ \hps{} and $+0.18$ \ir{} over \reg{}, paired, with \reg{} below on 82\,\% of prompts. This is not a finding about 4K generation; it is the scorers reporting that the 1K image, which they see in both cases, is a good image. The measurements that look at native resolution say the opposite: the detail statistic (standard deviation of the Laplacian at full resolution) is 4.2 for Lanczos and 16.5 for Real-ESRGAN against 41.1 for \reg{} and 38.3 for plain \cfg{} at $w = 16$; the texture statistic against real 2K references, \kid{}, is 0.036 and 0.026 against 0.023; and the crops in Figure~\ref{fig:upscale} show interpolated or invented texture against generated texture. The preference scorers applied to native-resolution crops (columns 4 and 5) do not separate the methods, because they are conditioned on a prompt that a crop does not depict; we report them to show that they cannot carry this comparison, not because they do. The honest statement is that a 1K-and-upscale pipeline is 40 times cheaper and indistinguishable from true 4K generation to every global scorer we have, and that what \reg{} buys, native detail at the native guidance weight, is visible in patch statistics and to the eye. A human study at native resolution is the instrument that should decide it, and we have not run one.

\begin{table*}[t]
\centering\footnotesize\setlength{\tabcolsep}{4pt}
\begin{tabular}{lrrrrrrrr}
\toprule
& \multicolumn{2}{c}{downscaled} & \multicolumn{2}{c}{native crops} & & & & \\
4K output, $n=50$ & \hps{} & \ir{} & \hps{} & \ir{} & patch-CLIP & \kid{} & detail & s/image \\
\midrule
1K plain CFG, Lanczos $4\times$ & 32.3 & 1.49 & 15.0 & -1.50 & 24.2 & 0.036 & 4.2 & 18 \\
1K plain CFG, Real-ESRGAN $4\times$ & 31.8 & 1.47 & 14.6 & -1.71 & 24.5 & 0.026 & 16.5 & 22 \\
4K plain CFG, $w=4$ & 14.3 & -1.27 & 9.2 & -2.16 & 13.1 & 0.151 & 19.0 & 697 \\
4K plain CFG, $w=16$ & 27.2 & 0.59 & 13.7 & -1.87 & 21.1 & 0.037 & 38.3 & 697 \\
\textbf{4K REG, $w=4$} & 30.4 & 1.31 & 14.6 & -1.74 & 23.6 & 0.023 & 41.1 & 796 \\
\bottomrule
\end{tabular}

\caption{Generate-then-upscale against 4K sampling on Lumina-Image~2.0, same 50 prompts and seeds. ``downscaled'': the scorers on a 1024-px downscale, as everywhere else in the paper; ``native crops'': the same scorers on four 1024-px quadrant crops at full resolution; detail: standard deviation of the Laplacian at full resolution; s/image on one RTX~5000 Ada.}
\label{tab:baselines}
\end{table*}

\paragraph{Hires fix.} The common practical pipeline between upscaling and sampling at 4K is to sample at 1K, upscale, add noise back and finish the trajectory at the target size. We run it with plain \cfg{} at the native weight in both stages: the 1K sample is upscaled $4\times$ by Lanczos, encoded, mixed with noise at the level of the step where the second stage starts, and denoised at 4K for the last 35\,\% or 60\,\% of the 30 steps (noise levels 0.75 and 0.90 under the time shift of 6). Table~\ref{tab:baselines4k} reports it on the 100 prompts. At strength 0.35 it repeats the pattern of the upscaled image: it is above \reg{} on the downscaled scorers ($+0.8$ \hps{} [0.4, 1.1], $+0.16$ \ir{} [0.09, 0.25], CLIP tied) at a third of the time, and it has no detail above the native resolution, with a detail statistic of 3.6 against 41.7 for \reg{}, below even the Lanczos upscale, and a \kid{} of 0.033 against 0.023. The second stage at the native weight does not add texture to the upscaled latent; it smooths it, which is consistent with the weak guidance of Section~\ref{sec:finding} acting on a latent whose layout is already fixed. Giving the second stage more of the trajectory does not help: at strength 0.60 the detail statistic is unchanged, out-of-focus blobs appear, and \reg{} is above it on \hps{} ($+1.7$ [1.2, 2.1]) and \kid{} (0.046 against 0.023). Re-tuning the second stage, which is the step \reg{} is meant to avoid, makes the pipeline stronger on these scores without changing the pattern: with $w = 16$ in the 4K stage (the 1K stage stays at 4) it reaches 31.2 \hps{}, $1.1$ [0.8, 1.5] above \reg{}, and a \kid{} of 0.027 against 0.023, with a detail statistic of 4.6 ($w = 8$ is in between: 31.0 \hps{}, \kid{} 0.031, detail 3.9). On the downscaled preference scorers, hires fix is therefore the strongest method we ran at 4K; \reg{} keeps the lower \kid{} and is the one with native-scale detail.

\paragraph{Adaptive Projected Guidance.} APG~\citep{apg2025} is designed to make large guidance weights usable by down-weighting the component of the update parallel to the conditional prediction, with a reverse momentum and a norm threshold. Since plain \cfg{} needs $w = 16$ at 4K, it is the natural fix to try on top of the re-tuned weight. On the 100 prompts at $w = 16$, neither the projection alone nor the full recipe (momentum $-0.5$, norm threshold 120 in our prediction units; without the threshold the momentum diverged at this weight) improves on plain \cfg{}: 23.5 and 20.7 \hps{} against 26.6 for plain $w = 16$, and \reg{} is $+6.5$ [5.7, 7.4] and $+9.4$ [8.3, 10.5] above them. Our reading is that the deficit of Section~\ref{sec:finding} sits in the base prediction, and a method that shrinks part of the update at a given weight does not address it; we have not tested this reading further. The settings are the published defaults transferred to a flow-matching model at a weight above their intended range; we did not search over them.

\begin{table*}[t]
\centering\footnotesize
\begin{tabular}{lrrrrrrrl}
\toprule
4K output, $n=100$ & \hps{} & \ir{} & CLIP & patch-CLIP & \kid{} & detail & s/image & \reg{} $-$ row \\
\midrule
Hires fix, $s=0.35$, $w=4$ & 30.8 & 1.48 & 37.6 & 24.5 & 0.033 & 3.6 & 253 & $-0.8$ [-1.1, -0.4] \\
Hires fix, $s=0.35$, $w=16$ & 31.2 & 1.46 & 37.8 & 24.8 & 0.027 & 4.6 & 257 & $-1.1$ [-1.5, -0.8] \\
Hires fix, $s=0.60$, $w=4$ & 28.4 & 1.31 & 36.8 & 20.6 & 0.046 & 3.6 & 441 & $+1.7$ [1.2, 2.1] \\
\midrule
HiFlow, $w=4$ at every stage & 30.4 & 1.46 & 37.5 & 24.0 & 0.033 & 15.1 & 303 & $-0.3$ [-0.7, 0.0] \\
HiFlow, official stage ratios & 30.7 & 1.46 & 37.5 & 24.3 & 0.031 & 16.0 & 303 & $-0.6$ [-1.0, -0.2] \\
\midrule
APG, projection only, $w=16$ & 23.5 & -0.05 & 33.2 & 19.0 & 0.059 & 32.5 & 697 & $+6.5$ [5.7, 7.4] \\
APG, full recipe, $w=16$ & 20.7 & -0.33 & 31.6 & 15.8 & 0.108 & 33.8 & 700 & $+9.4$ [8.3, 10.5] \\
\midrule
Plain CFG, $w=16$ & 26.6 & 0.56 & 35.0 & 21.1 & 0.038 & 37.2 & 697 & $+3.4$ [2.8, 4.1] \\
\textbf{REG, $w=4$} & 30.1 & 1.32 & 37.4 & 23.8 & 0.023 & 41.7 & 796 & -- \\
\bottomrule
\end{tabular}

\caption{Hires fix, HiFlow and Adaptive Projected Guidance at 4K on Lumina-Image~2.0, same prompts and seeds as Table~\ref{tab:main}. Columns as in Table~\ref{tab:baselines}; the last column is the paired \hps{} difference between \reg{} and the row (negative: the row scores higher). Hires fix: $s$ is the strength and $w$ the weight of the 4K stage. HiFlow is our port to Lumina-Image~2.0, described in the text.}
\label{tab:baselines4k}
\end{table*}

\paragraph{HiFlow.} HiFlow~\citep{hiflow2025} is the published latent-anchoring method closest to our setting (flow matching, a transformer backbone); it was released for FLUX, and we ported its algorithm to Lumina-Image~2.0 from the official code. The port is a 1K$\to$2K$\to$4K cascade on one 30-step schedule: each stage starts from the previous image, upsampled, sharpened and re-noised, and runs the last 16 (2K) and 10 (4K) steps, during which the low frequencies of the predicted clean image and the step-to-step change of the velocity are pulled toward the lower-resolution trajectory. All settings are the values of the official script. We did not port three FLUX-specific stabilisers of that script (a shifted patch grid, a fixed position-encoding factor and proportional attention) and use the same dynamic NTK extrapolation as every other row, so the rows in Table~\ref{tab:baselines4k} measure our port and not the released system. With the official ratios between the stage weights (4, 5.1, 6.9) it scores 30.7 \hps{}, $0.6$ [0.2, 1.0] above \reg{}; with the native weight at every stage, 30.4, a difference whose interval includes zero ($0.3$ [$-0.0$, 0.7]). \ir{} is higher than for \reg{} in both variants ($+0.14$ [0.05, 0.23]), CLIP is tied, \kid{} is 0.031 and 0.033 against 0.023, and the detail statistic is 16.0 and 15.1 against 41.7, at 303\,s per image against 796. The alignment terms thus recover part of the detail that hires fix lacks (16 against 4), at the same preference scores, and stay well below 4K sampling on the two patch-level measures.

\paragraph{Other published high-resolution methods.} FreCaS and ResMaster belong to the same latent-anchoring family as HiFlow and hires fix: they sample at the native resolution, upsample the result and continue at the target resolution, with a correction toward the low-resolution sample. They were published for U-Nets or for FLUX; we have not ported or run them. The family inherits the layout of the 1K sample by construction, and its two members that we ran score at or slightly above \reg{} on the downscaled preference scorers and worse than it on \kid{} and on detail (Table~\ref{tab:baselines4k}). The comparison that separates the two families is therefore one of native-scale detail, which the downscaled scorers do not see (Section~\ref{sec:limitations}); we do not have a human preference study at full resolution yet. The single-anchor row above is the member of the prediction-anchoring family (Upsample Guidance) that we can run on the same models.

\section{Limitations}
\label{sec:limitations}

\paragraph{What the scores can and cannot see.}
\hps{} and \ir{} are computed on a 1024-px downscale, so they reward a good 1K image at any output size and are blind to whether the detail above 1K is real. A 1K image upscaled four times scores \emph{above} \reg{} on both ($+1.9$ and $+1.5$ \hps{} for Lanczos and Real-ESRGAN upsampling of the native-weight 1K image, Section~\ref{sec:baselines}), and so do hires fix at low strength ($+0.8$ \hps{}, $+1.1$ with a re-tuned second stage) and our port of HiFlow ($+0.6$; Table~\ref{tab:baselines4k}). For the upscaled image this reflects the scorers and not 4K quality; for the two cascades, which have less native-scale detail than \reg{} but more than an upscale in the case of HiFlow, the downscaled scorers cannot say which output a viewer would prefer at full resolution, and we have not yet run the human study that could. Patch-level statistics (patch-CLIP, \kid{} on 1024-px patches, the preference scorers on native-resolution crops) and the crops in the figures are the measurements that distinguish generated detail from interpolated detail, and we report them next to the global scores wherever the two could disagree. A human study is the proper instrument and we have not run one.

\begin{figure*}[t]
\centering
\includegraphics[width=\textwidth]{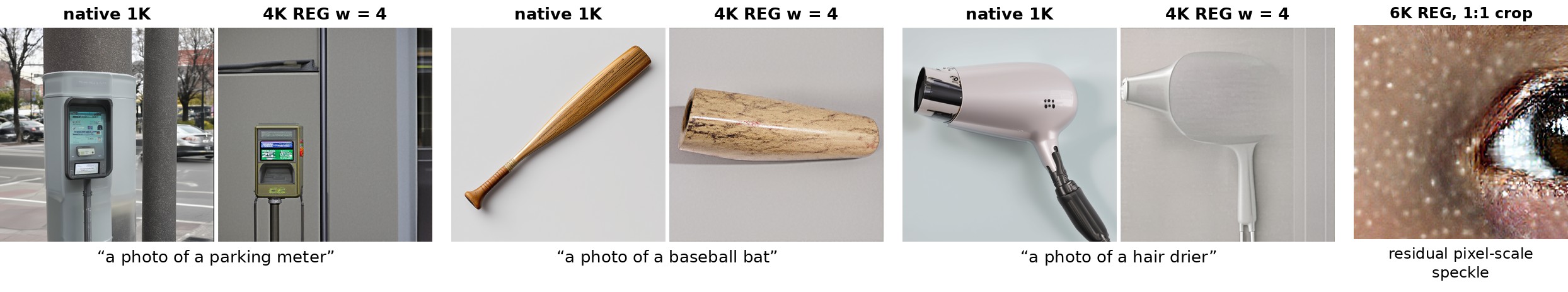}
\caption{Failure cases. Left: the three lowest-index GenEval prompts that Lumina-Image~2.0 gets right at 1K and \reg{} gets wrong at 4K. Right: 1:1 crop of a 6K \reg{} image with the residual pixel-scale speckle.}
\label{fig:failures}
\end{figure*}

\paragraph{Failure cases.}
Figure~\ref{fig:failures} shows where \reg{} at 4K is worse than the model at 1K. On GenEval it loses 68 prompts that the native image gets right (and gains 47); the three with the lowest index are single objects whose shape is simplified or truncated at 4K, real degradations and not detector noise. And the texture residual of Section~\ref{sec:main} is visible at 1:1: at 6K a pixel-scale speckle remains on smooth surfaces.

\paragraph{Scope of the evidence.}
Two models, both flow-matching transformers with rotary position encoding and real classifier-free guidance. FLUX.1-dev, whose guidance is distilled into the model, has a loader and a DyPE reproduction in our code but no \reg{} results, and nothing here says what happens when the guidance scale is an input to the network rather than a mixing weight. The main grid has 100 prompts per Lumina-Image~2.0 cell and 50 per Qwen-Image cell, with one seed per prompt; every claim is paired on the same prompts and seeds with bootstrap intervals, but these sizes limit what can be said about per-category or per-style effects, and the ablations other than Table~\ref{tab:ablation} and the upscale comparison are on 50. Extrapolation ratios run from 2.3 (Qwen-Image at 3K) to 6; at 6K a single 32\,GB card is at its limit for Lumina-Image~2.0, Qwen-Image (20B) does not fit there, and we have not tried larger.

\paragraph{The Qwen-Image 4K cell.}
On Qwen-Image at 4K \reg{} ties the best re-tuned plain weight on preference and alignment once both use the same (capped) noise schedule, and wins on \ir{} and duplicated subjects. We do not claim more than that for this cell, and we note that the stock schedule, which makes every method's 4K output painterly, is a confound a less careful comparison would have counted in \reg{}'s favour.

\paragraph{The Qwen-Image 5K cell.}
It was run under the stock, uncapped shift ($\mu = 5.65$) for every method. Part of \reg{}'s $+4.4$ \hps{} over plain $w = 16$ there may be tolerance of that schedule, and the capped-schedule comparison at 5K has not been run. On every Qwen-Image cell the anchor passes run at 1024\,px rather than at the 1328\,px native side, and the 5K cell's intermediate pass ($1.93\times$ native) sits at the edge of the octave rule.

\paragraph{What is derived and what is measured.}
The anchor's noise level is derived; the octave rule and the super-native factor $3w$ are measured constants, chosen on plateaus wide enough that the choice does not matter (Section~\ref{sec:ablation}), but we have no derivation for either. Perturbation guidance does not transfer through the anchor, and we leave the anchored form of its perturbation term untested.

\paragraph{Cost.}
\reg{} adds 4 to 14\,\% to the time per image. It does not reduce the cost of sampling at high resolution, which is dominated by the quadratic attention of the full-resolution pass; methods that generate at native resolution and upscale are an order of magnitude cheaper and are the right comparison when wall-clock time is the constraint and native detail is not.

\section{Conclusion}
\label{sec:conclusion}

Resolution extrapolation moves a diffusion transformer away from its training distribution, and the guidance weight tuned at the training resolution does not survive the move: its optimum shifts fourfold from 1K to 4K, and re-tuning it recovers only part of the loss. The cause is not the guidance signal but the coarse band of the base prediction, an error the conditional and unconditional branches share and no weight can remove. Taking that band from a pass where the model is native, octave by octave, and giving the band the model never saw three times the native weight keeps the native weight valid from 3K to 6K on Lumina-Image~2.0, ahead of the re-tuned weight at every size on preference, alignment, texture and a detector-based benchmark, at 4 to 14\,\% extra compute; on Qwen-Image it wins at 3K, ties at 4K under a capped schedule, and wins at 5K under the stock schedule. What remains open is stated above: the learned scorers cannot see detail above 1K and a human study is the instrument that should, the two constants of the rule are measured and not derived, and a pixel-scale texture residual grows with the extrapolation ratio. Guidance has been treated as a setting one inherits from the training resolution; under extrapolation it is part of what has to be extrapolated.

\bibliographystyle{plainnat}
\bibliography{refs}

\appendix
\section{Qwen-Image at 4K under the stock schedule}
\label{app:qwen-stock}

Qwen-Image's dynamic timestep shift is linear in the token count with no cap ($\mu = 2.35$ at 3K, $3.79$ at 4K). Table~\ref{tab:qwen-stock} is the 4K comparison under that stock schedule, before the one-change ablation of Section~\ref{sec:qwen} showed that the schedule, not the method, produces the painterly texture of every 4K image. Paired over the 50 prompts, \reg{} is $+6.6$ \hps{} [5.1, 8.2] over the native weight and $+1.7$ [0.8, 2.5] over the best plain weight here, against $+4.2$ and $+0.7$ under the capped schedule of the main table: part of the stock-schedule margin is \reg{} tolerating a poor schedule better than plain \cfg{} does, which is why the main text reports the capped comparison. At 5K only the stock-schedule comparison was run (Section~\ref{sec:qwen}).

\begin{table}[h]
\centering\footnotesize
\resizebox{\columnwidth}{!}{\begin{tabular}{lrrrrr}
\toprule
Qwen-Image 4K, stock schedule ($\mu = 3.79$), $n = 50$ & \hps{} & \ir{} & CLIP & \kid{} & dup. \\
\midrule
plain CFG, $w=4$ & 22.2 & 0.20 & 34.3 & 0.079 & 0\,\% \\
plain CFG, $w=16$ & 27.2 & 0.87 & 36.2 & 0.026 & 4\,\% \\
REG (with the 2048 pass), $w=4$ & 28.8 & 1.22 & 36.1 & 0.031 & 0\,\% \\
\bottomrule
\end{tabular}
}
\caption{Qwen-Image at 4K with the stock schedule; the \reg{} row keeps the intermediate pass at 2048 px that the rule as written drops for this model.}
\label{tab:qwen-stock}
\end{table}

\section{DrawBench: alignment scores per category}
\label{app:drawbench-clip}

\begin{table}[h]
\centering\footnotesize
\resizebox{\columnwidth}{!}{\begin{tabular}{lrrrrrr}
\toprule
& \multicolumn{3}{c}{CLIP} & \multicolumn{3}{c}{patch-CLIP} \\
Category & $w=4$ & $w=16$ & \textbf{REG} & $w=4$ & $w=16$ & \textbf{REG} \\
\midrule
Colors & 12.5 & 28.0 & \textbf{37.0} & 11.5 & 19.8 & \textbf{22.6} \\
Conflicting & 8.3 & 28.7 & \textbf{37.1} & 8.5 & 17.0 & \textbf{21.7} \\
Counting & 9.0 & 30.7 & \textbf{34.4} & 4.7 & 15.6 & \textbf{19.2} \\
DALL-E & 15.3 & 29.2 & \textbf{35.4} & 12.0 & 19.1 & \textbf{23.8} \\
Descriptions & 12.3 & 23.4 & \textbf{30.9} & 10.1 & 16.7 & \textbf{21.2} \\
Gary Marcus et al. & 9.8 & 31.9 & \textbf{37.4} & 8.4 & 19.3 & \textbf{24.2} \\
Misspellings & 12.3 & 15.2 & \textbf{24.2} & 13.1 & 14.8 & \textbf{19.6} \\
Positional & 10.1 & 30.5 & \textbf{37.4} & 6.9 & 15.9 & \textbf{19.9} \\
Rare Words & 15.8 & 16.8 & \textbf{19.5} & 16.1 & 17.0 & \textbf{19.0} \\
Reddit & 12.9 & 29.0 & \textbf{38.6} & 9.2 & 17.6 & \textbf{22.7} \\
Text & 7.8 & 27.4 & \textbf{37.4} & 7.2 & 16.4 & \textbf{21.3} \\
\midrule
All & 11.5 & 27.5 & \textbf{35.1} & 9.3 & 17.3 & \textbf{21.6} \\
\bottomrule
\end{tabular}
}
\caption{DrawBench at 4K on Lumina-Image~2.0: CLIP score on the downscaled image and patch-CLIP on 1024-px patches, per category ($\times 100$). Companion to Table~\ref{tab:drawbench}.}
\label{tab:drawbench-clip}
\end{table}

\section{The full weight sweep}
\label{app:sweep}

Table~\ref{tab:sweep} gives the \hps{} of plain \cfg{} at every guidance weight and size of the sweep of Section~\ref{sec:finding} (guidance over the whole trajectory; the 5K and 6K rows are from the 5K and 6K grids, where only the weights shown were run). The best weight per row is bold.

\begin{table*}[h]
\centering\footnotesize
\resizebox{0.8\textwidth}{!}{\begin{tabular}{lrrrrrrrrrr}
\toprule
Size & $n$ & $w=2$ & $w=3$ & $w=4$ & $w=5$ & $w=6$ & $w=8$ & $w=10$ & $w=12$ & $w=16$ \\
\midrule
1K & 200 & 30.8 & 31.5 & 31.8 & 32.0 & 32.1 & \textbf{32.1} & 32.1 & 32.0 & -- \\
2K & 100 & 26.6 & 28.9 & 29.8 & 30.4 & 30.9 & 31.3 & 31.5 & \textbf{31.6} & -- \\
3K & 100 & 12.1 & 18.3 & 22.0 & 24.3 & 25.7 & 27.5 & 28.6 & 29.2 & \textbf{29.7} \\
4K & 50 & -- & 10.6 & 14.3 & 17.8 & 20.3 & 24.1 & 25.5 & 26.2 & \textbf{27.2} \\
5K & 100 & -- & -- & 8.2 & -- & -- & 15.5 & -- & -- & \textbf{21.8} \\
6K & 100 & -- & -- & -- & -- & -- & -- & -- & -- & \textbf{14.2} \\
\bottomrule
\end{tabular}
}
\caption{Plain \cfg{} on Lumina-Image~2.0: \hps{} against the guidance weight at each output size.}
\label{tab:sweep}
\end{table*}

\section{Additional qualitative results}
\label{sec:more-qual}

\begin{figure*}[h]
\centering
\includegraphics[width=\textwidth]{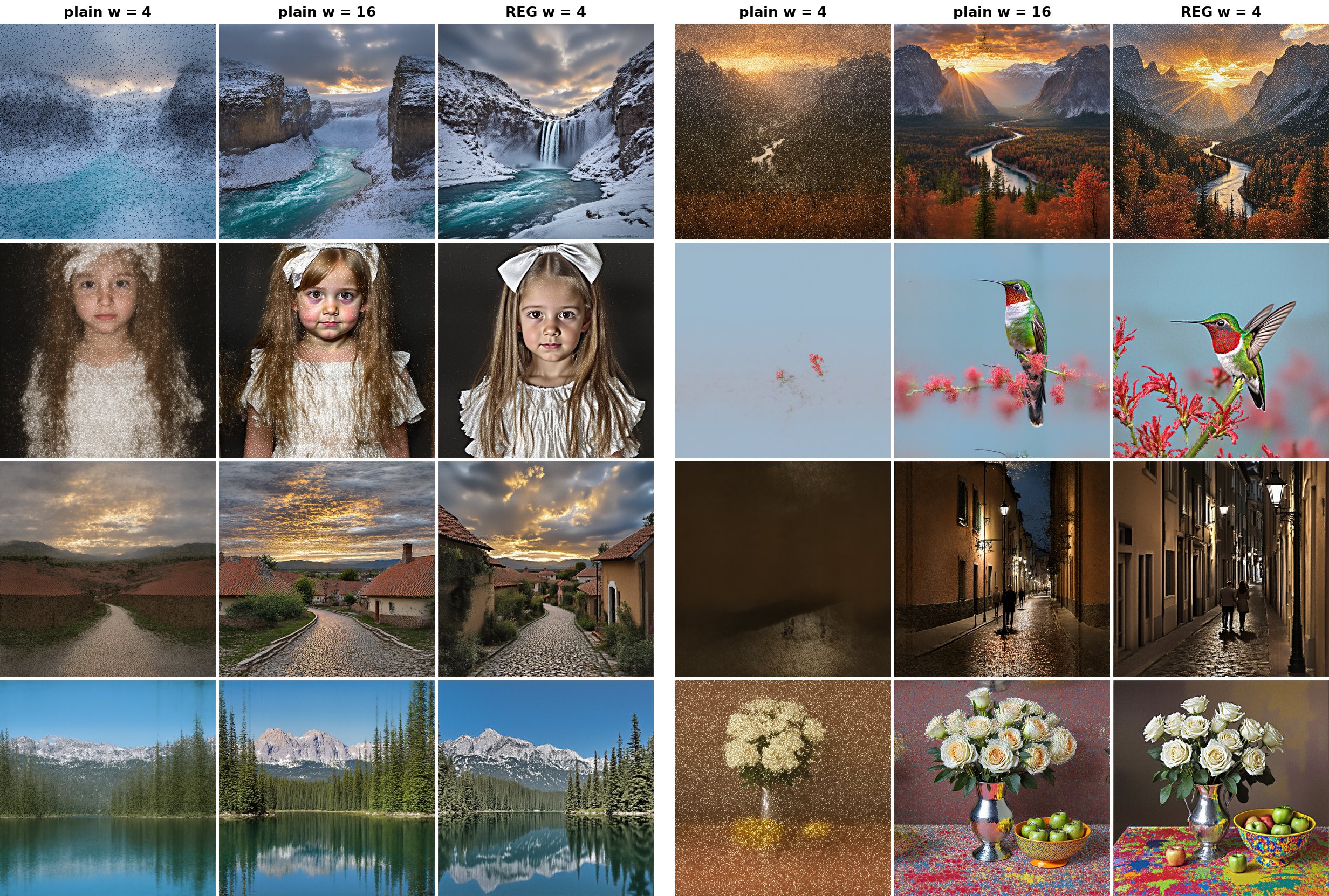}
\caption{Uncurated 4K samples on Lumina-Image~2.0: the first eight evaluation prompts in id order, same seed per row. In each block: plain \cfg{} at $w = 4$, plain \cfg{} at $w = 16$, \reg{} at $w = 4$.}
\label{fig:gallery}
\end{figure*}

\begin{figure}[h]
\centering
\includegraphics[width=\columnwidth]{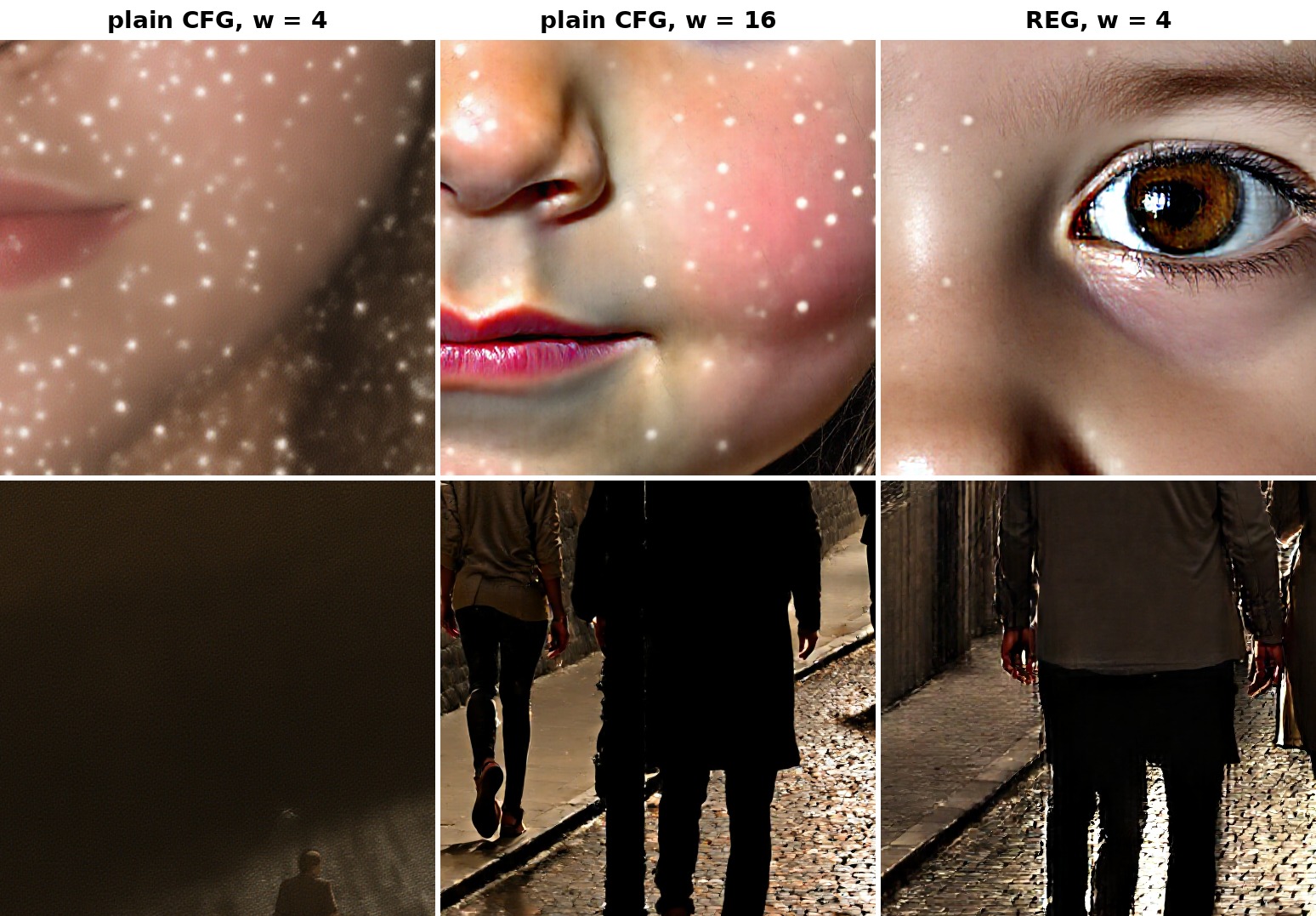}
\caption{512-px crops at 1:1 from 4K images, same window per row (the prompts and windows of Figure~\ref{fig:crops6k}): plain \cfg{} at $w = 4$ and $w = 16$, \reg{} at $w = 4$. The layouts differ between methods, so the window does not show the same content.}
\label{fig:crops4k}
\end{figure}

Figure~\ref{fig:gallery} is uncurated: the first eight evaluation prompts in id order at 4K. Figure~\ref{fig:crops4k} gives 1:1 crops at 4K, the companion of Figure~\ref{fig:crops6k}.

\section{Reproducibility}
\label{app:repro}

Every row of every table is one line of a JSONL job file in the repository (\texttt{jobs/}), run by \texttt{scripts/run\_grid.py}; the scored results are committed as CSV (\texttt{results/}), and the paper's tables are generated from them. Sampling: 30 steps for Lumina-Image~2.0 (fixed shift 6), 50 for Qwen-Image, dynamic NTK extrapolation of the rotary encoding, text embeddings cached, tiled VAE decoding. Scoring: HPSv2.1, ImageReward-v1.0, CLIP ViT-L/14 (open\_clip, laion2B), patch-FID/KID with 16 1024-px patches per image against 400 Aesthetic-4K references at 2K, OWL-ViT subject counting on the single-subject prompts, and a Laplacian speckle statistic. Paired bootstrap intervals use 10{,}000 resamples over prompts.

\end{document}